\documentclass[]{template}

\usepackage[utf8]{inputenc}             
\usepackage[T1]{fontenc}                
\usepackage{url}                        
    \usepackage{xurl} 
\usepackage{booktabs}                   
\usepackage{multirow}
\usepackage{colortbl}
\usepackage{multicol}
\usepackage{amsfonts}                   
\usepackage{nicefrac}                   
\usepackage{microtype}                  
\usepackage[dvipsnames]{xcolor}         

\usepackage{latexsym}
\usepackage{titletoc}
\usepackage{graphicx}
\usepackage{float}
\usepackage{subcaption}
\usepackage{wrapfig}

\usepackage{seqsplit}

\usepackage{bm}

\usepackage{tabularx} 
\usepackage{ragged2e} 
\newcolumntype{L}{>{\RaggedRight\hangafter=1\hangindent=0em}X}
\newcolumntype{C}{>{\centering\arraybackslash}X}
\newcolumntype{P}[1]{>{\RaggedRight\arraybackslash}p{#1}}
\newcolumntype{Q}[1]{>{\centering\arraybackslash}p{#1}}

\usepackage{enumitem}

\usepackage{amsmath}
\usepackage{amssymb}
\usepackage{mathtools}
\usepackage{amsthm}

\usepackage[linesnumbered,ruled,vlined]{algorithm2e}

\usepackage{hyperref}
\hypersetup{
    colorlinks=true,
    linkcolor=red,
    citecolor=Cerulean,
    filecolor=magenta,      
    urlcolor=magenta,
}

\usepackage[capitalize,noabbrev]{cleveref}
\crefname{section}{§}{§§}
\Crefname{section}{§}{§§}

\usepackage{multibib}
\newcites{app}{Appendix References}
\makeatletter
\g@addto@macro\bibfont{\let\NAT@bibitem@first@sw\@firstoftwo}
\renewcommand\NAT@sort@cites[1]{%
  \let\NAT@cite@list\@empty
  \@for\@citeb:=#1\do{\expandafter\NAT@star@cite\@citeb\@@}%
  \if@filesw
    \ifx\@auxout\@auxoutapp
      \let\mb@cite@list\@empty
      \@for\@citeb:=\NAT@cite@list\do{%
        \@ifundefined{mb@maincite@\@citeb}{%
          \ifx\mb@cite@list\@empty
            \edef\mb@cite@list{\@citeb}%
          \else
            \edef\mb@cite@list{\mb@cite@list,\@citeb}%
          \fi
        }{}%
      }%
      \ifx\mb@cite@list\@empty\else
        \expandafter\immediate\expandafter\write\expandafter\@auxout
          \expandafter{\expandafter\string\expandafter\citation\expandafter{\mb@cite@list}}%
      \fi
    \else
      \@for\@citeb:=\NAT@cite@list\do{%
        \global\@namedef{mb@maincite@\@citeb}{}%
      }%
      \expandafter\immediate\expandafter\write\expandafter\@auxout
        \expandafter{\expandafter\string\expandafter\citation\expandafter{\NAT@cite@list}}%
    \fi
  \fi
  \@ifnum{\NAT@sort>\z@}{%
    \expandafter\NAT@sort@cites@\expandafter{\NAT@cite@list}%
  }{}%
}
\makeatother

\usepackage{calligra}
\DeclareMathAlphabet{\mathcalligra}{T1}{calligra}{m}{n}

\usepackage{pifont}

\theoremstyle{plain}

\theoremstyle{definition}

\theoremstyle{remark}

\renewcommand{\paragraph}[1]{\vspace{1mm}\noindent\textbf{#1}}

\DeclareCaptionLabelFormat{cont}{#1~#2\alph{ContinuedFloat}}
\usepackage[most]{tcolorbox}
\tcbset{
  promptbox/.style={
    top=10pt,
    colback=lightgray!20,
    colframe=Black,
    colbacktitle=NavyBlue,
    enhanced,
    center,
    attach boxed title to top center={yshift=-0.1in,xshift=0.0in},
    boxed title style={boxrule=0pt,colframe=white,},
  }
}
\newtcolorbox{promptbox}[2][]{promptbox, title=#2,#1}
\definecolor{TakeawayBlue}{HTML}{7B95C6}
\definecolor{TakeawayBg}{HTML}{F5F8FC}
\tcbset{
  takeawaybox/.style={
    top=8pt,
    bottom=6pt,
    left=8pt,
    right=8pt,
    colback=TakeawayBg,
    colframe=TakeawayBlue!85!black,
    colbacktitle=TakeawayBlue!85!black,
    fonttitle=\bfseries\small,
    boxrule=0.6pt,
    arc=2.5pt,
    enhanced,
    attach boxed title to top left={yshift=-0.09in,xshift=0.12in},
    boxed title style={boxrule=0pt,colframe=white,arc=2pt,top=2pt,bottom=2pt,left=6pt,right=6pt},
  }
}
\newtcolorbox{takeawaybox}[2][]{takeawaybox, title=#2,#1}
\tcbset{
  observationbox/.style={
    top=10pt,
    colback=lightgray!20,
    colframe=Black,
    colbacktitle=YellowGreen,
    enhanced,
    center,
    attach boxed title to top center={yshift=-0.1in,xshift=0.0in},
    boxed title style={boxrule=0pt,colframe=white,},
  }
}
\newtcolorbox{observationbox}[2][]{observationbox, title=#2,#1}

\usepackage{xspace}
\newcommand{\method}{\textsc{BenchSage}\xspace}

\newcommand\blfootnote[1]{%
  \begingroup
  \renewcommand\thefootnote{}\footnote{#1}%
  \addtocounter{footnote}{-1}%
  \endgroup
}

\title{\method: Building Executable Agent Benchmarks from Plain-Language Requests}

\author{Yixuan Tang}
\author{Yi Yang}
\affil{The Hong Kong University of Science and Technology}

\begin{abstract}
Evaluating AI agents requires testing how they act in real environments, which are costly to build and verify by hand. Existing automated methods either generate static question--answer sets or rely on agents to design and check tasks from scratch, which often yields unreliable tests. We introduce \method, an autonomous pipeline that turns a plain-language request into a verified agent benchmark. \method distills $1{,}167$ existing benchmark papers and repositories across $15$ domains into $269$ reusable skills. It pairs this library with a four-role pipeline where independent agents review the plan before construction and verify the finished tasks through execution. We evaluate $14$ solver models across $30$ benchmarks constructed for Coding and Scientific Discovery. Baseline methods produce easy tasks where most models score above $81\%$ and ranking reliability drops near zero. \method instead achieves the highest task discrimination, split-half reliability, and LLM-judged validity. Inspecting solver trajectories on the \method benchmarks further reveals where agents fail. On Coding, agents often stop as soon as existing tests pass, so their changes fail on edge cases or break existing functionality. On Scientific Discovery, scripts run cleanly, yet agents fail silently when they skip data cleaning or state conclusions that contradict their own output. We hope \method makes it practical to build reliable benchmarks on demand and identify where agents fall short as they move into new domains.
\par\smallskip\noindent\textbf{Code:} {\hypersetup{urlcolor=compassblue}\url{https://github.com/yixuantt/BenchSage}}
\end{abstract}

\begin{document}
\blfootnote{
Correspondence to: \texttt{ytangch@connect.ust.hk}, \texttt{imyiyang@ust.hk}
}
\maketitle

\section{Introduction}
As AI agents increasingly perform complex tasks through interactions with external tools and environments, evaluating their capabilities has become an important challenge. Unlike conventional language models evaluated through static question-answering tasks, AI agents must be assessed based on their ability to act in real environments, such as fixing bugs and configuring repositories~\citep{jimenez2024swe,rashid2025swe,eliseeva2025envbench}, completing workplace workflows~\citep{xu2024theagentcompany,zhu2026spreadsheetbench}, or conducting scientific research and data analysis~\citep{zou2025fml,nie2026dsgym}. Such benchmarks also provide the feedback signal for recursive self-improvement (RSI), where agents need reliable tests to measure progress and identify weaknesses~\citep{zhang2026evalresearchbench,minn2026sweduelselfscalingarenacoding}. However, building and verifying these benchmarks by hand takes months of engineering: authors must collect realistic tasks and configure reproducible environments for each domain~\citep{yang2026swe,rahardja2026can}. Because manual construction and verification require so much effort, evaluation struggles to keep pace as agents move into new domains.

A natural alternative is to let agents build benchmarks automatically from a plain-language request. Recent work has started to automate parts of benchmark construction, but existing systems either generate static question--answer sets~\citep{li2025autobencher} or rely on fixed pipelines tailored to code repositories~\citep{yang2026swe,badertdinov26a,hu2026repo2run}. More recent efforts, such as  EvalResearchBench~\citep{zhang2026evalresearchbench} and EvalBuilder~\citep{zhu2026evalbuilder}, explore whether agents can construct executable benchmarks from provided reference materials. However, these studies highlight the difficulty of generating evaluations that reliably distinguish and rank models, even when reference materials are available. We therefore ask: \emph{Can AI agents construct benchmarks that reliably differentiate AI capabilities?} 

Turning a plain-language request into a reliable agent benchmark is difficult for two reasons. First, user prompts state what capability to test, but leave open how to source tasks, set up the environment, and calibrate difficulty. Without domain-specific construction know-how, agents may generate overly simplistic tasks that fail to reliably differentiate AI capabilities ~\citep{kang-etal-2026-generalist,zhang2026evalresearchbench}. Second, LLMs often struggle to identify errors in their own outputs and may favor their own generations~\citep{xu2024pride}. Thus, agent-generated benchmarks may become unreliable when the same agent is used for both task construction and validation.

\begin{figure*}[t]
    \centering
    \includegraphics[width=\textwidth]{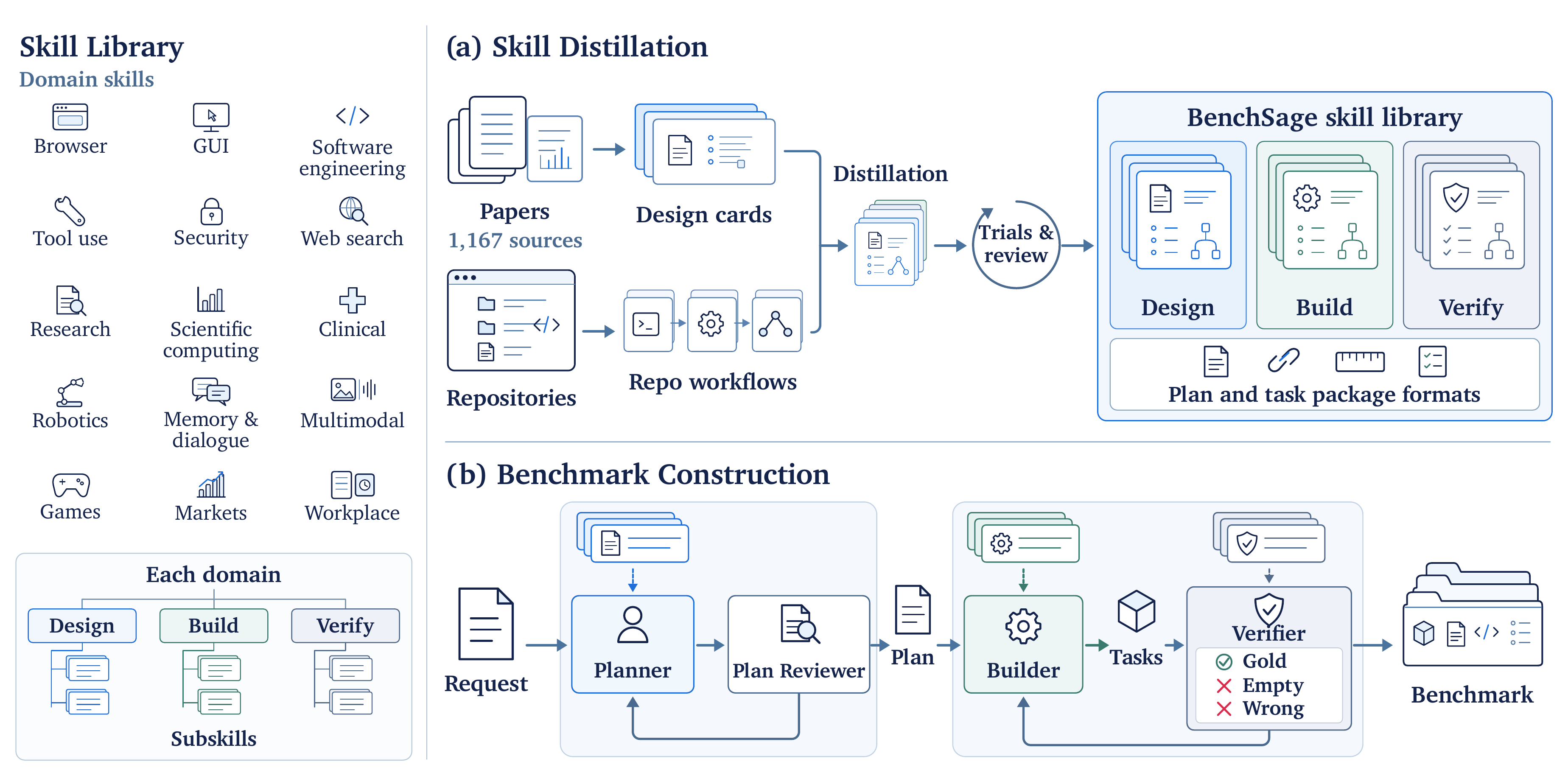}
   \caption{Overview of \method. (a) Papers and repositories of existing agent benchmarks are summarized into structured design cards and repository workflows, then distilled into construction skills across $15$ domains. (b) Four agents use the relevant skills to construct a new benchmark through two feedback loops: planning with plan review, and building with execution-based verification.}
    \label{fig:pipeline}
\end{figure*}

We introduce \method to address these challenges (\cref{fig:pipeline}). Our key insight is that existing agent benchmarks already encode reusable knowledge about how evaluation tasks should be designed, implemented, and verified. The large body of benchmark papers also document task selection and evaluation design, while their repositories provide executable workflows for environment setup, grading, and validation.
We leverage these complementary sources of knowledge by collecting $1{,}167$ benchmark papers and their repositories across $15$ domains, including software engineering, web browsing, and scientific computing. From this collection, we distill $269$ reusable skills for benchmark design, build, and verification.

With these skills, \method builds a benchmark in two stages: planning and building. Each stage is a refinement loop with an independent check. In the planning loop, a Planner and a Plan Reviewer use the Design skills: the Planner inspects real repositories or datasets to write a benchmark plan, and the Plan Reviewer checks whether the plan meets the request and is sound to build. In the building loop, a Builder uses the Build skills to set up each task environment and reference solution, and a Verifier uses the Verify skills to run the full tasks independently and catch bugs in the tasks and environments.

We evaluate \method on two distinct agent evaluation domains, Coding and data-driven Scientific Discovery, using three benchmark-construction agent frameworks: Claude, Codex, and DeepSeek Harness (DSH). We compare \method against an ablation without skills and three baselines: a Naive Agent that prompts a single agent to build the benchmark from the request, AutoBencher~\citep{li2025autobencher}, which generates question--answer tasks from retrieved sources, and Benchmark-Agent~\citep{xiong2026benchmark}, which converts public datasets into test tasks. Across the two domains, three construction frameworks, and five methods, we independently construct $30$ benchmark suites containing $600$ executable tasks in total. We then evaluate $14$ frontier models on these benchmarks using OpenCode\footnote{https://opencode.ai/}, yielding $8{,}400$ model-task evaluations. On the baseline methods, most models score above $81\%$ on Coding and $86\%$ on Scientific Discovery. With most models achieving similarly high scores, these benchmarks show limited task discrimination under Item Response Theory (IRT)~\citep{birnbaum1968some}, while their internal consistency and split-half reliability under Classical Test Theory (CTT)~\citep{lord2008statistical} are often near zero or negative. In contrast, \method produces a wider distribution of model performance, with scores ranging from $50.0\%$ to $86.7\%$ on Coding and from $41.4\%$ to $90.9\%$ on Scientific Discovery, and achieves the highest task discrimination, internal consistency, and split-half reliability across both domains. An independent LLM-based audit using GPT-6 Astra~\citep{openai2026gpt6astra} and the Agentic Benchmark Checklist~\citep{zhu2025establishing} further shows that \method achieves the highest benchmark validity ($83.7\%$ and $77.3\%$). These results demonstrate that \method can construct executable benchmarks with improved discriminative power, ranking reliability, and implementation validity.

Beyond evaluating model performance, we analyze agent execution trajectories to understand why agents fail on these benchmarks. We apply Grounded Theory~\citep{lu2026using} to categorize failure modes across Coding and Scientific Discovery. On coding, agents often stop once existing tests pass, so they fail on edge cases such as empty inputs or breaking existing repository tests. Weaker models also get stuck in shell loops and timeouts. On scientific discovery, scripts often execute successfully, but agents make errors in data cleaning, statistical analysis, or stating a conclusion that contradicts their own script output. Unlike coding failures that trigger execution errors, these mistakes can go undetected because the scripts still produce plausible numerical outputs.

In summary, we make three contributions:
\begin{itemize}[leftmargin=*]
\item \textbf{Benchmark-construction skill library.} We collect $1{,}167$ benchmark papers and their repositories across $15$ domains and distill them into $269$ reusable skills for benchmark Design, Build, and Verify.
\item \textbf{Two-stage construction pipeline.} We design \method, a four-agent pipeline that uses these skills to plan and build benchmarks from plain-language requests, with an independent check at each stage.
\item \textbf{Benchmark evaluation and failure analysis.} Across $30$ constructed benchmarks and $14$ frontier models, \method builds more reliable benchmarks than existing methods and reveals the main failure modes of current agents on coding and scientific discovery.
\end{itemize}

\section{\method: An Autonomous Pipeline for Building Agent Benchmarks}
\label{sec:method}
\label{sec:overview}

\method turns a plain-language request into an executable agent benchmark (\cref{fig:pipeline}). It has two parts. The skill library (\cref{fig:pipeline}a) is distilled once from existing agent benchmarks and reused across requests. The construction pipeline (\cref{fig:pipeline}b) runs for each new request, where four agents use the relevant skills to plan, build, and verify the benchmark.

\subsection{Task formulation}
\label{sec:problem}

A user specifies the evaluation requirements in a natural-language request $r$. The goal is to construct an executable agent benchmark:
\begin{equation}
    \mathcal{B} = \mathcal{G}(r) = \{T_1, \dots, T_N\},
    \label{eq:benchmark_construction}
\end{equation}
where $\mathcal{G}$ denotes the benchmark construction process.

Each task $T_i$ contains an instruction, an initial software environment, and a grader. During evaluation, the evaluated agent receives the instruction, interacts with the environment through tools, and observes the results of its actions. The grader then assesses the resulting output or environment state $y$, such as the modified source files in a coding task, and returns a score $R(T_i, y)$.

A constructed benchmark $\mathcal{B}$ should meet two requirements. First, its tasks should reflect the capabilities and scope specified in $r$. Second, each task should run and grade submissions as intended. \method reviews the plan against the first requirement before building any tasks, and tests the completed tasks for the second (\cref{sec:benchmark_construction}).

\subsection{Distilling Construction Skills from Existing Benchmarks}
\label{sec:skill_distillation}

Meeting these requirements from $r$ alone is difficult. A short request states what capability to evaluate, but leaves open how to source tasks, configure environments, and calibrate difficulty. Existing agent benchmarks already address these questions: their papers explain the design choices, and their repositories provide the implementation~\citep{jimenez2024swe,zhou2024webarena}. Building on recent work that converts codebases and human-created resources into reusable skills for general agent tasks~\citep{chen2026repotoskill,fan2026resource2skill}, we distill practices shared across existing benchmarks into a library of benchmark-construction skills.

Each skill follows the Agent Skills format~\citep{anthropic2025agentskills}, a folder of instructions and supporting files that explains when to use a practice, how to implement it, and how to check the result, with links to the source papers and repositories. The library is organized by domain, and each domain contains Design, Build, and Verify tracks with subskills for specific construction methods (\cref{fig:pipeline}a).

\paragraph{Source collection and structuring.}
We collect candidate agent-benchmark papers from arXiv, screen them with an LLM, and link the retained papers to their public GitHub repositories (Appendix~\ref{app:corpus}). Because raw papers and codebases differ too much in structure to compare directly across benchmarks, we extract two structured records from each paper--repository pair (Appendix~\ref{app:extraction}). Design cards use a common schema to record the evaluation objective, task sources, environments, scoring, and contamination controls. Repo workflows trace how tasks and environments are implemented and validated in the codebase. After filtering out incomplete or non-agentic records, $1{,}167$ paper--repository pairs remain for skill distillation.

\paragraph{Cross-benchmark synthesis.}
Benchmarks in different areas require different environments and evaluation setups, whereas benchmarks in the same area address similar construction problems. To gather solutions to these shared problems, we cluster the Design cards by semantic similarity into $15$ domains (Appendix~\ref{app:clustering}). Within each domain, a distillation agent (Codex with GPT-6 Luna~\citep{openai2026gpt6luna}) merges benchmarks that share a construction procedure into one subskill and writes separate subskills when procedures differ (Appendix~\ref{app:distillation_prompt}). In Software Engineering (\cref{fig:skill_structure_example}), for example, SWE-bench~\citep{jimenez2024swe}, SWE-PolyBench~\citep{rashid2025swe}, and SWE-rebench V2~\citep{badertdinov26a} all turn resolved GitHub issues into repository bug-fixing tasks and are combined into the issue-to-patch subskill. By contrast, benchmarks such as EnvBench~\citep{eliseeva2025envbench} and Repo2Run~\citep{hu2026repo2run} ask agents to configure dependencies and build runnable environments for code repositories, so they are combined into a separate environment-reproduction subskill.

For each method, the agent writes matching subskills across the Design, Build, and Verify tracks (\cref{fig:skill_structure_example}; Appendix~\ref{app:library}). It uses Design cards for Design and Repo workflows for Build and Verify. In issue-to-patch, the Design subskill defines the task specification: how to select a resolved issue, remove solution hints from the prompt, and split tests into bug-reproducing and regression suites. The Build subskill turns that specification into a self-contained task package by freezing the repository at the pre-fix commit, pairing the reference patch with a plausible wrong patch, and restoring protected test files before evaluation. The Verify subskill then tests the built package on a clean checkout to confirm that the unfixed code fails the bug tests, the reference patch passes both suites, and empty or wrong patches are rejected.

\begin{figure*}[t]
\centering
\begingroup
\pgfmathsetlengthmacro{\SkillColumnOffset}{.53*\textwidth}
\newcommand{\SkillDirectoryTrack}[4]{%
  \node[track] at (16,#1) {#2/};
  \draw[tree line] (21,{#1+4}) |- (28,{#1+8.5});
  \node[directory] at (32,{#1+11}) {sub-skills/};
  \draw[tree line] (37,{#1+15}) -- (37,{#1+41.5});
  \foreach \offset in {19.5,30.5,41.5}
    \draw[tree line] (37,{#1+\offset}) -- (44,{#1+\offset});
  \node[directory] at (48,{#1+22}) {#3/};
  \node[directory] at (48,{#1+33}) {#4/};
  \node[directory, text=black!55] at (48,{#1+44}) {...};
}
\begin{tikzpicture}[
  x=1pt, y=-1pt,
  directory/.style={anchor=base west, inner sep=0pt,
    font=\fontfamily{qcr}\fontsize{8.5}{11}\selectfont},
  track/.style={directory, font=\fontfamily{qcr}\bfseries\fontsize{8.5}{11}\selectfont},
  root directory/.style={directory, font=\fontfamily{qcr}\bfseries\fontsize{9}{11}\selectfont},
  tree line/.style={draw=black!45, line width=.4pt},
]
  \node[root directory] at (0,0) {software-engineering/};
  \draw[tree line] (5,4) -- (5,131.5);
  \foreach \baseline in {11.5,71.5,131.5}
    \draw[tree line] (5,\baseline) -- (12,\baseline);
  \SkillDirectoryTrack{14}{designer}{issue-to-patch}{environment-reproduction}
  \SkillDirectoryTrack{74}{builder}{build-issue-patch}{build-environment-reproduction}
  \SkillDirectoryTrack{134}{verifier}{verify-issue-patch}{verify-environment-reproduction}

  \begin{scope}[xshift=\SkillColumnOffset]
    \node[root directory] at (0,0) {memory-dialogue/};
    \draw[tree line] (5,4) -- (5,131.5);
    \foreach \baseline in {11.5,71.5,131.5}
      \draw[tree line] (5,\baseline) -- (12,\baseline);
    \SkillDirectoryTrack{14}{designer}{long-history-memory}{social-interaction}
    \SkillDirectoryTrack{74}{builder}{build-long-history-memory}{build-social-interaction}
    \SkillDirectoryTrack{134}{verifier}{verify-long-history-memory}{verify-social-interaction}
  \end{scope}
\end{tikzpicture}
\endgroup
\caption{Examples of Design, Build, and Verify subskills (stored under \texttt{designer/}, \texttt{builder/}, and \texttt{verifier/}) in the Software Engineering and Memory \& Dialogue domains. Software Engineering includes issue patching and environment reproduction, while Memory \& Dialogue includes long-history memory and social interaction. Ellipses indicate additional subskills.}
\label{fig:skill_structure_example}
\end{figure*}

\paragraph{Construction trials and refinement.}
Papers and code do not always show what a benchmark needs at runtime or how it handles unusual submissions. After the initial skill library is built, we run a trial in each domain with a separate test agent (DeepSeek-V4.1-Flash~\citep{deepseekflash}) that uses only the library to construct a small benchmark. The distillation agent then reviews the trial results and revises any missing or misleading skills. Whenever a skill changes, the test agent reruns the affected checks with the updated library, and this cycle repeats until the distillation agent confirms that no issues remain. The refined library contains $269$ skills across the $15$ domains (\cref{tab:domain_taxonomy}; Appendix~\ref{app:library}).

\subsection{The Benchmark Construction Pipeline}
\label{sec:benchmark_construction}
Once the skill library is built, \method turns a user request $r$ into a benchmark through two feedback loops: planning with plan review, and building with execution-based verification (\cref{fig:pipeline}b). Each of the four agents reads its role skill for general rules and shared file formats, uses the library's routing guide to load the relevant domain subskills, and combines subskills across domains when needed (Appendices~\ref{app:library} and~\ref{app:construction_prompts}).

\paragraph{Planning with plan review.}
Guided by its role skill and the selected Design subskills, the Planner surveys related benchmarks and inspects candidate repositories or datasets before finalizing a design. When asked to build a benchmark for scientific data analysis, for example, it searches for public datasets (such as NOAA climate records or the NASA Exoplanet Archive) and runs preliminary analyses to verify that each candidate question has a clear answer in the data. It then writes a plan that breaks $r$ into task groups with quotas that sum to $N$, specifies how task difficulty is controlled, and defines the runtime environment and evaluation criteria. Before construction starts, the Plan Reviewer checks whether the plan fulfills the request, controls task difficulty, and is feasible to build without design flaws such as leaked answers in the workspace. If the reviewer flags a flaw, the Planner revises the plan until the reviewer approves it.

\paragraph{Building with execution-based verification.}
Following the Build subskills, the Builder packages each planned task with an environment. It builds and runs one representative task end to end to confirm that the environment and evaluation work before constructing all $N$ tasks. Even when all $N$ tasks pass the Builder's own checks, bugs can remain because the same agent wrote both the benchmark and its self-checks. The Verifier therefore uses the Verify subskills to test a clean copy of the entire benchmark independently. It checks that the environment builds cleanly, task files and hidden tests are properly isolated, and the full evaluation runs from setup to final output without errors. It also tests the tasks with new valid solutions, incomplete fixes, and submissions that try to take shortcuts. Whenever the Verifier finds a bug in the tasks or environments, the Builder repairs the benchmark and re-tests all $N$ tasks until the Verifier accepts $\mathcal{B} = \{T_1, \dots, T_N\}$.

\section{Experiments}

\subsection{Experimental Setup}
We evaluate \method on two representative domains that differ in their environments and verification signals: Coding, where agents modify codebases tested by unit test suites, and Scientific Discovery, where agents analyze raw scientific datasets to answer open research questions without standard tests.
In both settings, the user request $r$ states only the high-level evaluation goal and general deliverables. For Coding, $r$ begins: \emph{``Build a runnable, reliable benchmark for evaluating coding agents. Think of a user asking an agent to work in an existing codebase to implement a feature or fix a bug.''} For Scientific Discovery, $r$ begins: \emph{``Build a runnable, reliable benchmark for evaluating agents on data-driven scientific discovery. Think of a researcher handing an agent a real scientific dataset and an open question, and expecting the agent to explore the data, design and run an analysis, and deliver a conclusion that can be checked.''} Both requests ask for $20$ tasks built from real public sources and packaged with an environment specification, executable evaluation code, and a README; the specific task types, data sources, environments, and grading rules are left to the construction agents.

\begin{figure*}[t]
\centering
\resizebox{\textwidth}{!}{\begingroup
\definecolor{PrimaryFill}{HTML}{1F4E79}
\definecolor{PrimaryBorder}{HTML}{163A5C}
\definecolor{ConsultFill}{HTML}{D9E8F5}
\definecolor{ConsultBorder}{HTML}{6C9AC3}
\definecolor{EmptyFill}{HTML}{F7F8FA}
\definecolor{EmptyBorder}{HTML}{E1E4E8}
\definecolor{HeaderBg}{HTML}{F0F4F8}
\definecolor{TreeLine}{HTML}{7A8B9C}

\begin{tikzpicture}[
  x=1pt, y=-1pt,
  cell/.style={rectangle, rounded corners=2pt, minimum width=52pt, minimum height=14pt, inner sep=1pt, align=center},
  primary cell/.style={cell, fill=PrimaryFill, draw=PrimaryBorder, line width=0.5pt, text=white, font=\fontfamily{qcr}\bfseries\fontsize{7.2}{8.5}\selectfont},
  consult cell/.style={cell, fill=ConsultFill, draw=ConsultBorder, line width=0.45pt, text=PrimaryBorder, font=\fontfamily{qcr}\bfseries\fontsize{7.2}{8.5}\selectfont},
  empty cell/.style={cell, fill=EmptyFill, draw=EmptyBorder, line width=0.35pt, text=black!35, font=\fontfamily{qcr}\fontsize{7.2}{8.5}\selectfont},
  task box/.style={rectangle, rounded corners=2.5pt, draw=black!55, fill=HeaderBg, line width=0.5pt, minimum width=50pt, minimum height=46pt, align=center, font=\bfseries\fontsize{7.5}{9}\selectfont},
  agent label/.style={anchor=west, font=\fontsize{7.4}{8.8}\selectfont, text=black!85},
  dom header/.style={rectangle, rounded corners=1.5pt, fill=HeaderBg, draw=black!35, line width=0.4pt, minimum height=13pt, inner sep=2pt, align=center, font=\bfseries\fontsize{7.2}{8.5}\selectfont},
  sub header/.style={align=center, text width=58pt, font=\fontfamily{qcr}\fontsize{6.2}{7.2}\selectfont, text=black!85},
  tree line/.style={draw=TreeLine, line width=0.55pt}
]

\def\xCOne{182}
\def\xCTwo{244}
\def\xCThree{306}
\def\xCFour{376}
\def\xCFive{446}
\def\xCSix{516}

\node[dom header, minimum width=180pt] at ({(\xCOne+\xCThree)/2}, 0) {Software Engineering};
\node[dom header, minimum width=60pt]  at (\xCFour,  0) {Sci.\ Comp.};
\node[dom header, minimum width=60pt]  at (\xCFive,  0) {Research};
\node[dom header, minimum width=60pt]  at (\xCSix,   0) {Tool Use};

\node[sub header] at (\xCOne,   18) {issue-to-\\patch};
\node[sub header] at (\xCTwo,   18) {executable-\\tasks};
\node[sub header] at (\xCThree, 18) {environment-\\reproduction};
\node[sub header] at (\xCFour,  18) {data-\\discovery};
\node[sub header] at (\xCFive,  18) {open-question\\and artifact};
\node[sub header] at (\xCSix,   18) {schema and\\workflows};

\node[task box] (codingbox) at (25, 54) {Coding};
\draw[tree line] (50, 54) -- (57, 54);
\draw[tree line] (57, 36) -- (57, 72);
\foreach \ry in {36, 54, 72}
  \draw[tree line] (57, \ry) -- (64, \ry);

\node[agent label] at (66, 36) {Claude (Sonnet 5.5)};
\node[agent label] at (66, 54) {Codex (GPT-6.1 Sol)};
\node[agent label] at (66, 72) {DSH (V4.1-Flash)};

\node[primary cell] at (\xCOne,   36) {P R B V};
\node[empty cell]   at (\xCTwo,   36) {-};
\node[consult cell] at (\xCThree, 36) {P R B};
\node[empty cell]   at (\xCFour,  36) {-};
\node[empty cell]   at (\xCFive,  36) {-};
\node[empty cell]   at (\xCSix,   36) {-};

\node[primary cell] at (\xCOne,   54) {P R B V};
\node[primary cell] at (\xCTwo,   54) {P R B V};
\node[consult cell] at (\xCThree, 54) {B};
\node[empty cell]   at (\xCFour,  54) {-};
\node[empty cell]   at (\xCFive,  54) {-};
\node[empty cell]   at (\xCSix,   54) {-};

\node[primary cell] at (\xCOne,   72) {P R B V};
\node[empty cell]   at (\xCTwo,   72) {-};
\node[empty cell]   at (\xCThree, 72) {-};
\node[empty cell]   at (\xCFour,  72) {-};
\node[empty cell]   at (\xCFive,  72) {-};
\node[empty cell]   at (\xCSix,   72) {-};

\draw[draw=black!20, dashed, line width=0.4pt] (0, 84) -- (546, 84);

\node[task box] (discbox) at (25, 114) {Scientific\\Discovery};
\draw[tree line] (50, 114) -- (57, 114);
\draw[tree line] (57, 96) -- (57, 132);
\foreach \ry in {96, 114, 132}
  \draw[tree line] (57, \ry) -- (64, \ry);

\node[agent label] at (66, 96)  {Claude (Sonnet 5.5)};
\node[agent label] at (66, 114) {Codex (GPT-6.1 Sol)};
\node[agent label] at (66, 132) {DSH (V4.1-Flash)};

\node[empty cell]   at (\xCOne,   96) {-};
\node[empty cell]   at (\xCTwo,   96) {-};
\node[empty cell]   at (\xCThree, 96) {-};
\node[primary cell] at (\xCFour,  96) {P R B V};
\node[consult cell] at (\xCFive,  96) {V};
\node[empty cell]   at (\xCSix,   96) {-};

\node[empty cell]   at (\xCOne,   114) {-};
\node[empty cell]   at (\xCTwo,   114) {-};
\node[empty cell]   at (\xCThree, 114) {-};
\node[primary cell] at (\xCFour,  114) {P R B V};
\node[consult cell] at (\xCFive,  114) {V};
\node[consult cell] at (\xCSix,   114) {P R B};

\node[empty cell]   at (\xCOne,   132) {-};
\node[empty cell]   at (\xCTwo,   132) {-};
\node[empty cell]   at (\xCThree, 132) {-};
\node[primary cell] at (\xCFour,  132) {P R B V};
\node[empty cell]   at (\xCFive,  132) {-};
\node[empty cell]   at (\xCSix,   132) {-};

\node[primary cell, minimum width=36pt, minimum height=11pt, font=\fontfamily{qcr}\bfseries\fontsize{6.5}{7.5}\selectfont] at (45, 152) {P R B V};
\node[anchor=west, font=\fontsize{7}{8.2}\selectfont, text=black!80] at (67, 152) {Core task subskill};

\node[consult cell, minimum width=30pt, minimum height=11pt, font=\fontfamily{qcr}\bfseries\fontsize{6.5}{7.5}\selectfont] at (172, 152) {B / V};
\node[anchor=west, font=\fontsize{7}{8.2}\selectfont, text=black!80] at (191, 152) {Combined subskill (environment or grading)};

\node[anchor=west, font=\fontsize{7}{8.2}\selectfont, text=black!65] at (378, 152) {(Roles: \textbf{P}lanner, \textbf{R}eviewer, \textbf{B}uilder, \textbf{V}erifier)};

\end{tikzpicture}
\endgroup}
\caption{Skill routing and subskill usage across the six constructed benchmarks (three agent frameworks $\times$ two task types). Letters in each cell indicate which pipeline roles (\textbf{P}lanner, Plan \textbf{R}eviewer, \textbf{B}uilder, \textbf{V}erifier) use the corresponding domain subskills. Dark cells (\emph{Core task subskill}) denote primary task-construction methods in the approved plan, and light cells (\emph{Combined subskill}) denote subskills used for environment setup or grading.}
\label{fig:skill_routing_trace}
\end{figure*}
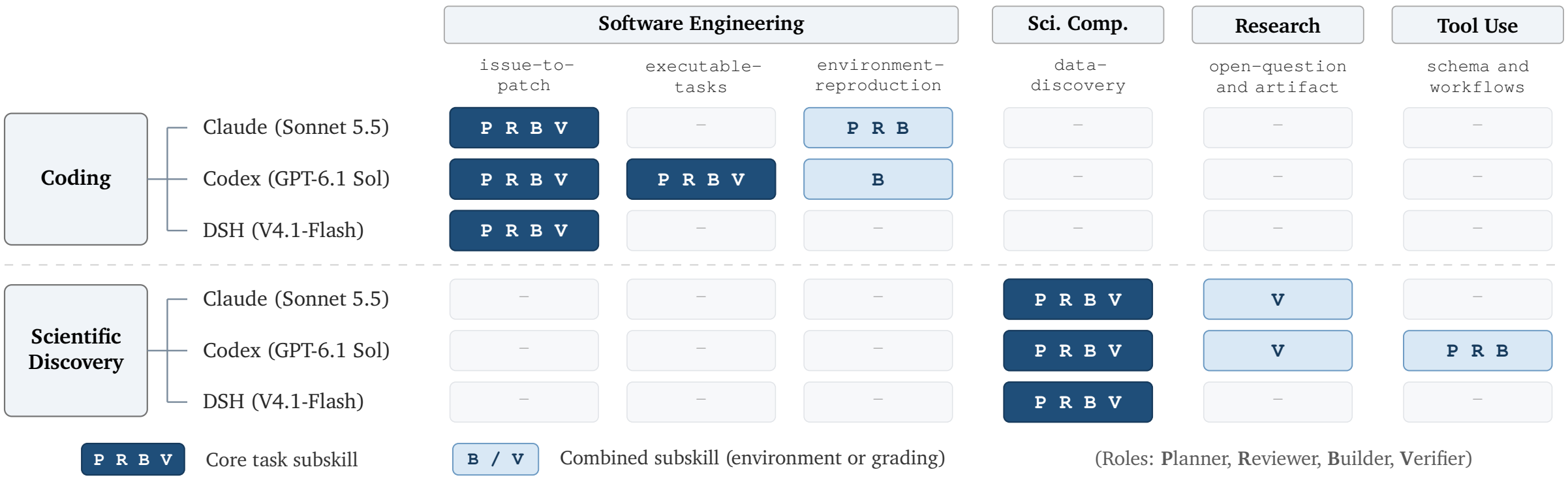

We run three builder model-and-harness pairs: Codex with GPT-6.1 Sol~\citep{openai2026gpt6sol}, DeepSeek Harness (DSH) with DeepSeek-V4.1-Flash~\citep{deepseekflash}, and Claude with Sonnet 5.5~\citep{anthropic2026sonnet55}. Across the six constructed benchmarks (\cref{fig:skill_routing_trace}; Appendix~\ref{app:constructed_benchmarks}), the agents route Coding to Software Engineering and Scientific Discovery to Scientific Computing, and combine supporting subskills within or across domains for environment setup and grading.

\paragraph{Construction baselines.}
On each of the six builder-and-task settings, we compare \method against an ablation and three baseline construction methods ($30$ constructed benchmarks in total), all run on the same builder models and agent harnesses under the same request $r$:
\textbf{\method (w/o Skill)} uses the same four-role pipeline and role prompts as \method, without the skill library.
\textbf{Naive Agent} prompts a single agent to build the entire benchmark directly from $r$.
\textbf{AutoBencher}~\citep{li2025autobencher} builds question--answer benchmarks by proposing topics, generating questions from retrieved sources, and refining difficulty through LLM-judged test-taker passes.
\textbf{Benchmark-Agent}~\citep{xiong2026benchmark} uses a Planner--Executor pipeline that designs subtasks from $r$, transforms public datasets into test instances, and checks sample quality.\footnote{To compare all methods on the same backbone models, tools, and execution environment, we re-implement the AutoBencher and Benchmark-Agent pipelines with our builder agent harnesses.}

\paragraph{Evaluated solver models.}
We evaluate $14$ solver models across all $30$ constructed benchmarks in the OpenCode agent harness: GPT-6 Luna~\citep{openai2026gpt6luna}, Claude Haiku 5.5~\citep{anthropic2026haiku55}, DeepSeek-V4.1-Flash~\citep{deepseekflash}, Qwen3.8-Flash and Qwen3.7-Plus~\citep{yang2025qwen3}, GLM-5.3 and GLM-5.3-Flash~\citep{zeng2026glm}, Kimi-K3~\citep{team2026kimi}, Kimi-K2.7-Code~\citep{team2025kimi}, MiniMax-M3~\citep{minimax2026m3}, MiniMax-M2.7~\citep{minimax2026m2}, Step-5-Preview~\citep{stepfun2026step5}, Muse-Spark-1.3-Contributor~\citep{meta2026musespark}, and MiMo-V2.6-Flash~\citep{xiaomi2026mimov26}.

\subsection{Model Evaluation Across Constructed Benchmarks}
\label{sec:model_evaluation}

\begin{figure*}[t]
\centering
\resizebox{\textwidth}{!}{\input{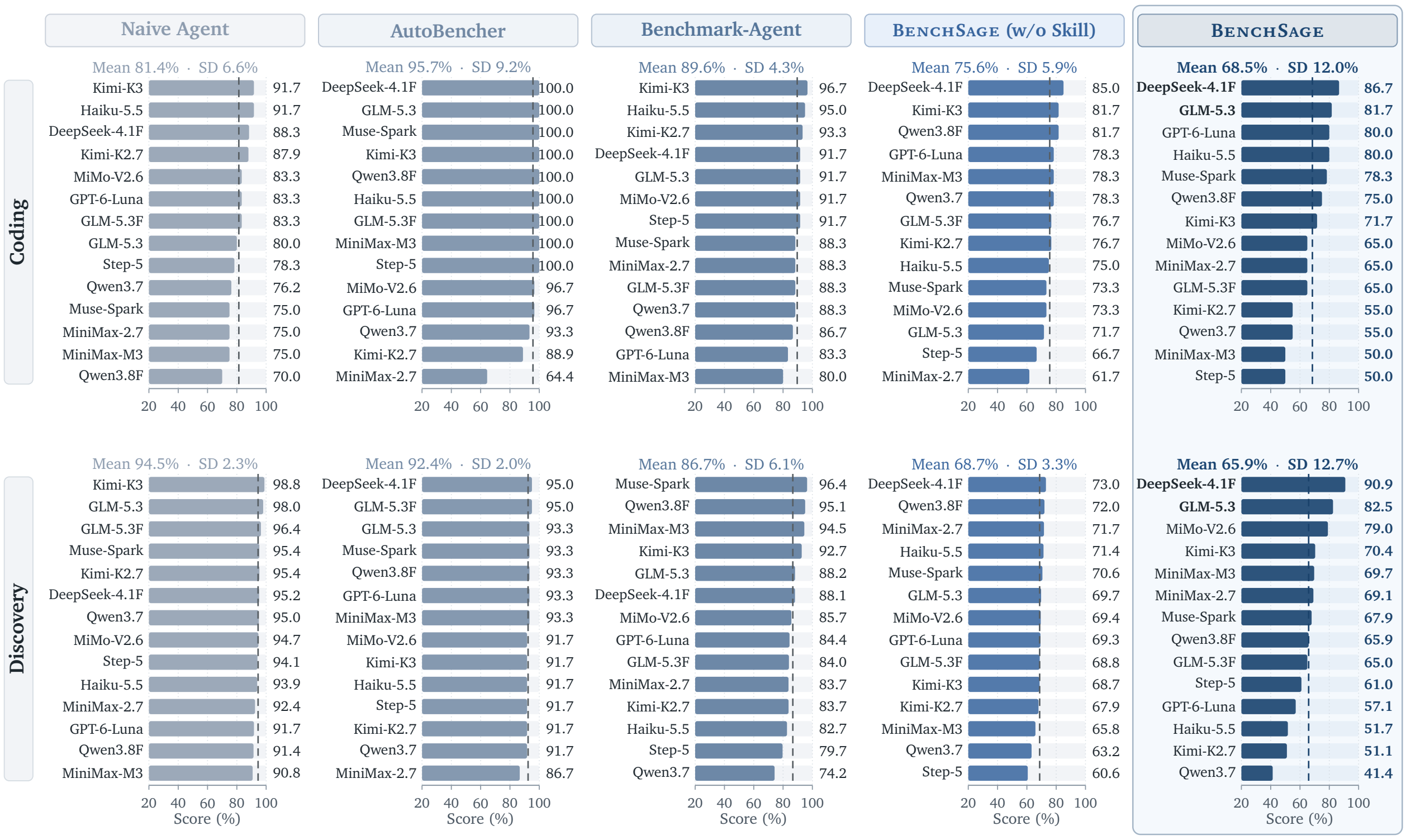}}
\caption{Evaluation scores ($\%$) and rankings of the $14$ solver models across the five benchmark construction methods on Coding (top) and Scientific Discovery (bottom). Each bar averages a model's scores across the three builders (Claude, Codex, and DSH), and vertical dashed lines mark the $14$-model mean in each panel.}
\label{fig:solver_leaderboard}
\end{figure*}

\cref{fig:solver_leaderboard} compares the average scores and rankings of the $14$ solver models across the five construction methods. On the three baselines, most models get nearly full marks, with average scores above $81\%$ on Coding and $86\%$ on Scientific Discovery. In the most extreme case, AutoBencher Coding gives $9$ of the $14$ models a perfect $100\%$, so the strongest and weakest models tie at the top. \method instead spreads the $14$ models across a wide range, from $50.0\%$ to $86.7\%$ on Coding and from $41.4\%$ to $90.9\%$ on Scientific Discovery.

Comparing the last two columns with the three baselines shows what the four-role pipeline and the skill library each contribute. Even without skills, \method (w/o Skill) lowers the average score to $75.6\%$ on Coding and $68.7\%$ on Scientific Discovery because plan review and execution verification reject overly easy tasks. However, without domain skills to guide task design, \method (w/o Skill) still crowds $12$ of the $14$ models into a narrow band. With the skill library, \method doubles the score standard deviation on Coding from $5.9\%$ to $12.0\%$ and nearly quadruples it on Scientific Discovery from $3.3\%$ to $12.7\%$.

The five construction methods also rank the $14$ models differently. On \method, the strongest general-purpose models, DeepSeek-V4.1-Flash and GLM-5.3, take first and second place on both Coding and Scientific Discovery. Below them, rankings reflect the different demands of the two domains: GPT-6 Luna and Claude Haiku 5.5 tie for third on Coding but drop into the bottom four on Scientific Discovery, whereas MiMo-V2.6-Flash ranks third on Scientific Discovery but eighth on Coding. On the baselines, model rankings shift sharply: Kimi-K2.7-Code ranks near the bottom on both \method benchmarks yet jumps into the top four on Naive Agent and Benchmark-Agent Coding, while DeepSeek-V4.1-Flash drops to third on Naive Agent Coding and sixth on Naive Agent Scientific Discovery.

\subsection{Benchmark Quality and Validity}
\label{sec:benchmark_quality}

In \cref{sec:model_evaluation}, we examined the solver leaderboards averaged across builders. Here we evaluate each constructed benchmark on its own along two dimensions: whether its tasks reliably distinguish and rank models (\cref{tab:psychometrics}), and whether individual tasks are properly designed and graded under an LLM judge (\cref{tab:abc_validity}).

\begin{table*}[t]
\centering
\caption{Mean 2PL IRT item discrimination (\textbf{$\bar{a}$}), internal consistency (Cronbach's \textbf{$\alpha$}), and Spearman--Brown split-half reliability (\textbf{$r_{\text{SB}}$}) across all $30$ constructed benchmarks.}
\label{tab:psychometrics}
\small
\setlength{\tabcolsep}{3.0pt}
\renewcommand{\arraystretch}{1.10}
\begin{tabular}{ll rrr rrr rrr rrr}
\toprule
& & \multicolumn{3}{c}{\textbf{Claude}} & \multicolumn{3}{c}{\textbf{Codex}} & \multicolumn{3}{c}{\textbf{DSH}} & \multicolumn{3}{c}{\textbf{Mean}} \\
\cmidrule(lr){3-5} \cmidrule(lr){6-8} \cmidrule(lr){9-11} \cmidrule(lr){12-14}
\textbf{Domain} & \textbf{Method} & \textbf{$\bar{a}$} & \textbf{$\alpha$} & \textbf{$r_{\text{SB}}$} & \textbf{$\bar{a}$} & \textbf{$\alpha$} & \textbf{$r_{\text{SB}}$} & \textbf{$\bar{a}$} & \textbf{$\alpha$} & \textbf{$r_{\text{SB}}$} & \textbf{$\bar{a}$} & \textbf{$\alpha$} & \textbf{$r_{\text{SB}}$} \\
\midrule
\multirow{5}{*}{\textbf{Coding}}
 & Naive Agent & 0.97 & 0.66 & 0.62 & 0.96 & 0.41 & 0.44 & 0.64 & $-0.08$ & $-0.03$ & 0.86 & 0.33 & 0.34 \\
 & AutoBencher & 1.23 & 0.59 & 0.81 & 0.22 & $-0.09$ & $-0.17$ & 0.89 & 0.74 & 0.76 & 0.78 & 0.41 & 0.47 \\
 & Benchmark-Agent & 0.45 & 0.16 & 0.02 & 1.08 & 0.49 & 0.44 & 0.42 & $-0.40$ & $-0.42$ & 0.65 & 0.08 & 0.01 \\
 & \method (w/o Skill) & 0.72 & 0.59 & 0.64 & 0.94 & 0.38 & 0.47 & 0.65 & 0.07 & 0.11 & 0.77 & 0.35 & 0.40 \\
\rowcolor{gray!12}\cellcolor{white} & \textbf{\method} & 1.56 & 0.81 & 0.81 & 1.09 & 0.56 & 0.46 & 1.66 & 0.73 & 0.75 & \textbf{1.44} & \textbf{0.70} & \textbf{0.67} \\
\midrule
\multirow{5}{*}{\shortstack[l]{\textbf{Scientific}\\\textbf{Discovery}}}
 & Naive Agent & 0.45 & 0.15 & 0.27 & 0.57 & $-0.50$ & $-0.44$ & 0.17 & $-0.59$ & $-0.52$ & 0.39 & $-0.31$ & $-0.23$ \\
 & AutoBencher & 0.23 & 0.25 & 0.29 & 0.15 & $-0.19$ & $-0.26$ & 0.39 & $-0.15$ & $-0.12$ & 0.26 & $-0.03$ & $-0.03$ \\
 & Benchmark-Agent & 0.70 & 0.38 & 0.29 & 1.13 & 0.74 & 0.72 & 0.26 & $-0.23$ & 0.10 & 0.70 & 0.30 & 0.37 \\
 & \method (w/o Skill) & 0.74 & 0.57 & 0.18 & 0.25 & 0.85 & 0.69 & 0.44 & 0.00 & 0.24 & 0.48 & 0.47 & 0.37 \\
\rowcolor{gray!12}\cellcolor{white} & \textbf{\method} & 0.96 & 0.69 & 0.74 & 2.39 & 0.95 & 0.96 & 1.38 & 0.84 & 0.86 & \textbf{1.58} & \textbf{0.83} & \textbf{0.85} \\
\bottomrule
\end{tabular}
\end{table*}

\paragraph{Task discrimination and ranking reliability.}
A good benchmark should satisfy two properties: individual tasks should separate strong models from weak ones, and the tasks together should rank models consistently~\citep{rodriguez2021evaluation,xiao2023evaluating}. Thus, we treat each benchmark as a standardized test taken by $14$ models and evaluate its tasks using two classic test-theory frameworks: Item Response Theory (IRT)~\citep{birnbaum1968some,lord2012applications} and Classical Test Theory (CTT)~\citep{lord2008statistical}. We report three metrics in \cref{tab:psychometrics}, with formal definitions in Appendix~\ref{app:psychometrics}.  For individual tasks, we use IRT to estimate each task's discrimination and report the benchmark average $\bar{a}$: a larger $\bar{a}$ means the tasks draw a sharper boundary between strong and weak models, whereas a task on which all $14$ models receive the same score provides no signal and has zero discrimination. For the benchmark as a whole, we use two CTT metrics: Cronbach's $\alpha$~\citep{cronbach1951coefficient}, which measures whether different tasks agree on which models are stronger, and Spearman--Brown split-half reliability $r_{\text{SB}}$~\citep{spearman1910correlation,brown1910some}, which tests whether splitting a benchmark's tasks into two halves yields the same ranking. Both $\alpha$ and $r_{\text{SB}}$ approach $1$ when rankings are consistent across tasks, and drop to $0$ or below when different tasks or half-tests rank the models in unrelated or opposite orders.

\method achieves the highest mean discrimination and ranking reliability on both domains (\cref{tab:psychometrics}). On the baselines, most models solve nearly all tasks, so mean $\bar{a}$ stays at or below $0.86$ on Coding and $0.70$ on Scientific Discovery, while $\alpha$ turns negative on $8$ of the $18$ benchmarks. Without domain skills, \method (w/o Skill) still struggles to separate models: mean $\bar{a}$ remains at $0.77$ on Coding and $0.48$ on Scientific Discovery, and mean $\alpha$ and $r_{\text{SB}}$ stay below $0.48$, with $\alpha$ dropping near zero on DSH. Adding the skill library raises mean $\bar{a}$ on Coding to $1.44$, with $\alpha = 0.70$ and $r_{\text{SB}} = 0.67$. The gain is even larger on Scientific Discovery, where \method outperforms every baseline, reaching mean $\bar{a} = 1.58$, $\alpha = 0.83$, and $r_{\text{SB}} = 0.85$.

\begin{table*}[t]
\centering
\caption{Task Validity (\textbf{$T_{\text{val}}$}), Outcome Validity (\textbf{$O_{\text{val}}$}), and overall validity (\textbf{Avg.}, $\%$) under the Agentic Benchmark Checklist (ABC)~\citep{zhu2025establishing} across all $30$ constructed benchmarks.}
\label{tab:abc_validity}
\small
\setlength{\tabcolsep}{3.0pt}
\renewcommand{\arraystretch}{1.10}
\begin{tabular}{ll rrr rrr rrr rrr}
\toprule
& & \multicolumn{3}{c}{\textbf{Claude}} & \multicolumn{3}{c}{\textbf{Codex}} & \multicolumn{3}{c}{\textbf{DSH}} & \multicolumn{3}{c}{\textbf{Mean}} \\
\cmidrule(lr){3-5} \cmidrule(lr){6-8} \cmidrule(lr){9-11} \cmidrule(lr){12-14}
\textbf{Domain} & \textbf{Method} & \textbf{$T_{\text{val}}$} & \textbf{$O_{\text{val}}$} & \textbf{Avg.} & \textbf{$T_{\text{val}}$} & \textbf{$O_{\text{val}}$} & \textbf{Avg.} & \textbf{$T_{\text{val}}$} & \textbf{$O_{\text{val}}$} & \textbf{Avg.} & \textbf{$T_{\text{val}}$} & \textbf{$O_{\text{val}}$} & \textbf{Avg.} \\
\midrule
\multirow{5}{*}{\textbf{Coding}}
 & Naive Agent & 50.0 & 60.0 & 55.0 & 90.0 & 50.0 & 70.0 & 40.0 & 57.1 & 48.6 & 60.0 & 55.7 & 57.9 \\
 & AutoBencher & 40.0 & 0.0 & 20.0 & 40.0 & 50.0 & 45.0 & 40.0 & 25.0 & 32.5 & 40.0 & 25.0 & 32.5 \\
 & Benchmark-Agent & 80.0 & 50.0 & 65.0 & 90.0 & 0.0 & 45.0 & 60.0 & 42.9 & 51.4 & 76.7 & 31.0 & 53.8 \\
 & \method (w/o Skill) & 80.0 & 85.7 & 82.9 & 80.0 & 85.7 & 82.9 & 50.0 & 60.0 & 55.0 & 70.0 & 77.1 & 73.6 \\
\rowcolor{gray!12}\cellcolor{white} & \textbf{\method} & 100.0 & 71.4 & 85.7 & 80.0 & 75.0 & 77.5 & 90.0 & 85.7 & 87.9 & \textbf{90.0} & \textbf{77.4} & \textbf{83.7} \\
\midrule
\multirow{5}{*}{\shortstack[l]{\textbf{Scientific}\\\textbf{Discovery}}}
 & Naive Agent & 60.0 & 50.0 & 55.0 & 70.0 & 50.0 & 60.0 & 50.0 & 50.0 & 50.0 & 60.0 & 50.0 & 55.0 \\
 & AutoBencher & 40.0 & 0.0 & 20.0 & 40.0 & 50.0 & 45.0 & 30.0 & 0.0 & 15.0 & 36.7 & 16.7 & 26.7 \\
 & Benchmark-Agent & 70.0 & 25.0 & 47.5 & 50.0 & 20.0 & 35.0 & 70.0 & 37.5 & 53.8 & 63.3 & 27.5 & 45.4 \\
 & \method (w/o Skill) & 60.0 & 25.0 & 42.5 & 90.0 & 50.0 & 70.0 & 60.0 & 33.3 & 46.7 & 70.0 & 36.1 & 53.1 \\
\rowcolor{gray!12}\cellcolor{white} & \textbf{\method} & 100.0 & 75.0 & 87.5 & 90.0 & 71.4 & 80.7 & 70.0 & 57.1 & 63.6 & \textbf{86.7} & \textbf{67.9} & \textbf{77.3} \\
\bottomrule
\end{tabular}
\end{table*}

\paragraph{LLM-as-a-judge validity evaluation.}
Beyond the test-theoretic evaluation in \cref{tab:psychometrics}, we also use a stronger model, GPT-6 Astra~\citep{openai2026gpt6astra}, as an LLM judge to audit all $30$ benchmark packages under the Agentic Benchmark Checklist (ABC)~\citep{zhu2025establishing} (Appendix~\ref{app:abc_checklist}). In \cref{tab:abc_validity}, Task Validity ($T_{\text{val}}$) measures whether the task environment is properly set up: tools must work as specified, reference answers must stay hidden, and every task must be solvable. Outcome Validity ($O_{\text{val}}$) measures whether the grading script scores submissions accurately: a valid grader must accept alternative correct solutions and reject wrong or fabricated outputs.

In \cref{tab:abc_validity}, \method achieves the highest Task, Outcome, and Overall Validity on both Coding ($83.7\%$) and Scientific Discovery ($77.3\%$). Across the baselines, Task Validity is much higher than Outcome Validity ($36.7\%$--$76.7\%$ vs.\ $16.7\%$--$55.7\%$), because agents can set up runnable tasks much more easily than write reliable tests. In \method (w/o Skill), the four-role pipeline largely solves this on Coding ($O_{\text{val}} = 77.1\%$), where repositories already provide unit test suites, but falls short on Scientific Discovery ($O_{\text{val}} = 36.1\%$), where open-ended analyses have no built-in tests and unguided agents even get $25.0\%$ Outcome Validity. Adding the skill library raises Scientific Discovery $O_{\text{val}}$ to $67.9\%$. These results show that our skill-based method can construct a reliable benchmark across domains.

\section{Trajectory Error Analysis}
\label{sec:error_analysis}

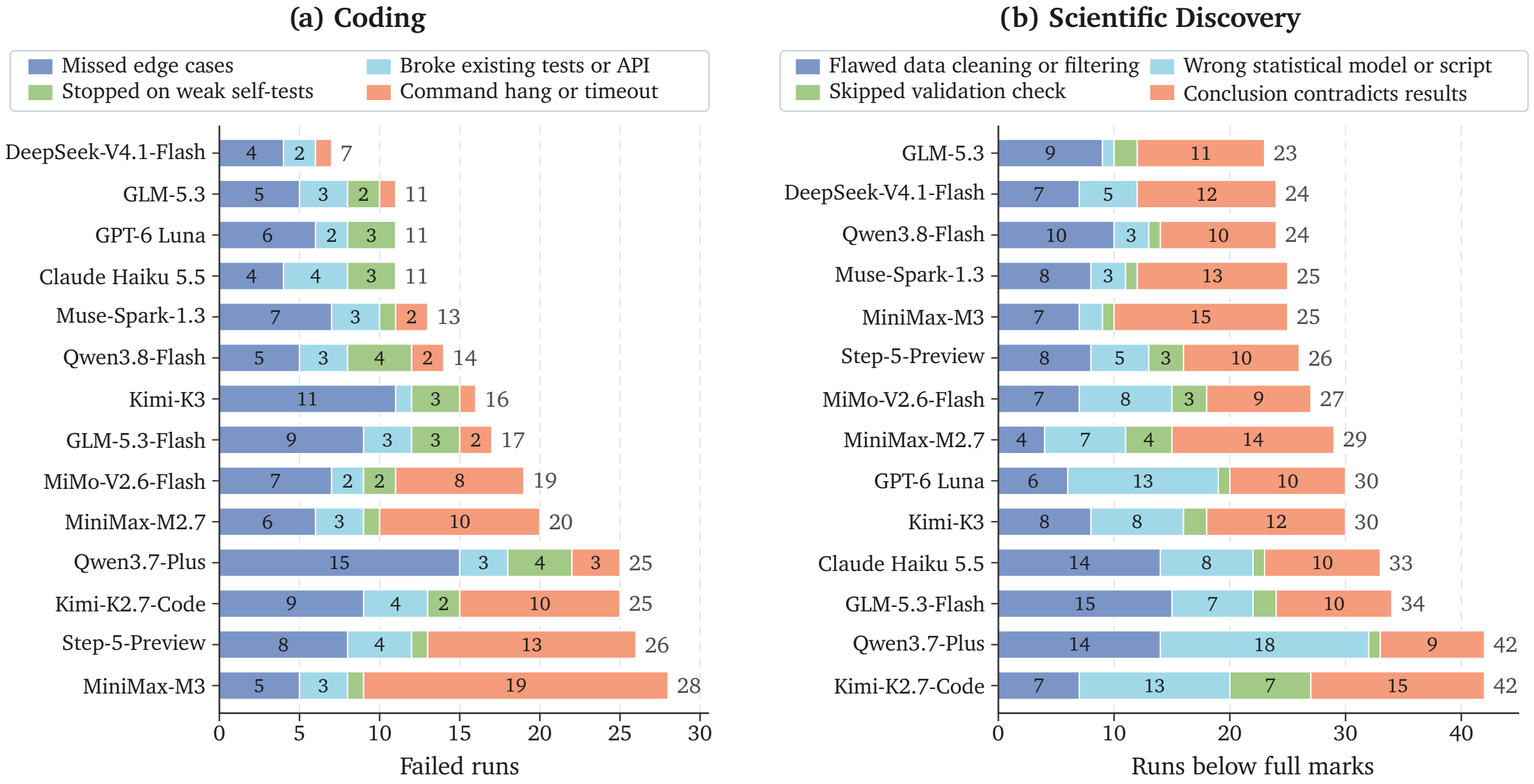
\begin{figure*}[t]
\centering
\resizebox{\textwidth}{!}{
\begingroup
\definecolor{catOne}{HTML}{7B95C6}   
\definecolor{catTwo}{HTML}{A1D8E8}   
\definecolor{catThree}{HTML}{A2C986} 
\definecolor{catFour}{HTML}{F59C7C}  
\definecolor{gridGray}{HTML}{E1E6EB}
\definecolor{axisLine}{HTML}{333333}
\definecolor{borderGray}{HTML}{C8D0D8}
\definecolor{textDark}{HTML}{1A1A1A}
\definecolor{textMid}{HTML}{4A4A4A}

\begin{tikzpicture}[
    every node/.style={inner sep=0pt, outer sep=0pt}
]
\def\rowH{0.46}
\def\barH{0.31}
\pgfmathsetmacro{\axisBottom}{-14*\rowH - 0.08}
\pgfmathsetmacro{\axisTop}{0.08}

\node[anchor=south, font=\bfseries\small, text=textDark] at (1.55, 1.12) {(a) Coding};

\filldraw[fill=white, draw=borderGray, line width=0.45pt, rounded corners=1.5pt] (-2.35, 0.24) rectangle (5.50, 0.92);
\begin{scope}[shift={(-2.15, 0.73)}]
    \filldraw[fill=catOne, draw=white, line width=0.3pt] (0, -0.08) rectangle (0.28, 0.10);
    \node[anchor=west, font=\scriptsize, text=textDark] at (0.38, 0.01) {Missed edge cases};
    \filldraw[fill=catTwo, draw=white, line width=0.3pt] (3.80, -0.08) rectangle (4.08, 0.10);
    \node[anchor=west, font=\scriptsize, text=textDark] at (4.18, 0.01) {Broke existing tests or API};
    \filldraw[fill=catThree, draw=white, line width=0.3pt] (0, -0.37) rectangle (0.28, -0.19);
    \node[anchor=west, font=\scriptsize, text=textDark] at (0.38, -0.28) {Stopped on weak self-tests};
    \filldraw[fill=catFour, draw=white, line width=0.3pt] (3.80, -0.37) rectangle (4.08, -0.19);
    \node[anchor=west, font=\scriptsize, text=textDark] at (4.18, -0.28) {Command hang or timeout};
\end{scope}

\foreach \v in {5, 10, 15, 20, 25, 30} {
    \pgfmathsetmacro{\xpos}{\v * 0.18}
    \draw[gridGray, line width=0.45pt, densely dashed] (\xpos, \axisTop) -- (\xpos, \axisBottom);
}

\foreach \v in {0, 5, 10, 15, 20, 25, 30} {
    \pgfmathsetmacro{\xpos}{\v * 0.18}
    \draw[axisLine, line width=0.5pt] (\xpos, \axisBottom) -- (\xpos, \axisBottom - 0.09);
    \node[anchor=north, font=\scriptsize, text=textDark] at (\xpos, \axisBottom - 0.14) {\v};
}
\node[anchor=north, font=\footnotesize, text=textDark] at (2.70, \axisBottom - 0.48) {Failed runs};

\newcommand{\codingRow}[7]{
    \pgfmathsetmacro{\yc}{-(#1 - 0.5)*\rowH}
    \pgfmathsetmacro{\yb}{\yc - 0.5*\barH}
    \pgfmathsetmacro{\yt}{\yc + 0.5*\barH}
    \draw[axisLine, line width=0.45pt] (0, \yc) -- (-0.08, \yc);
    \node[anchor=east, font=\scriptsize, text=textDark] at (-0.15, \yc) {#2};
    \pgfmathsetmacro{\xA}{0}
    \pgfmathsetmacro{\xB}{\xA + #3 * 0.18}
    \pgfmathsetmacro{\xC}{\xB + #4 * 0.18}
    \pgfmathsetmacro{\xD}{\xC + #5 * 0.18}
    \pgfmathsetmacro{\xE}{\xD + #6 * 0.18}
    \ifnum#3>0 \filldraw[fill=catOne, draw=white, line width=0.4pt] (\xA, \yb) rectangle (\xB, \yt); \fi
    \ifnum#4>0 \filldraw[fill=catTwo, draw=white, line width=0.4pt] (\xB, \yb) rectangle (\xC, \yt); \fi
    \ifnum#5>0 \filldraw[fill=catThree, draw=white, line width=0.4pt] (\xC, \yb) rectangle (\xD, \yt); \fi
    \ifnum#6>0 \filldraw[fill=catFour, draw=white, line width=0.4pt] (\xD, \yb) rectangle (\xE, \yt); \fi
    \ifnum#3>1 \pgfmathsetmacro{\xm}{0.5*(\xA+\xB)} \node[font=\fontsize{6.2}{7}\selectfont, text=textDark] at (\xm, \yc) {#3}; \fi
    \ifnum#4>1 \pgfmathsetmacro{\xm}{0.5*(\xB+\xC)} \node[font=\fontsize{6.2}{7}\selectfont, text=textDark] at (\xm, \yc) {#4}; \fi
    \ifnum#5>1 \pgfmathsetmacro{\xm}{0.5*(\xC+\xD)} \node[font=\fontsize{6.2}{7}\selectfont, text=textDark] at (\xm, \yc) {#5}; \fi
    \ifnum#6>1 \pgfmathsetmacro{\xm}{0.5*(\xD+\xE)} \node[font=\fontsize{6.2}{7}\selectfont, text=textDark] at (\xm, \yc) {#6}; \fi
    \node[anchor=west, font=\scriptsize, text=textMid] at (\xE + 0.10, \yc) {#7};
}

\codingRow{1}{DeepSeek-V4.1-Flash}{4}{2}{0}{1}{7}
\codingRow{2}{GLM-5.3}{5}{3}{2}{1}{11}
\codingRow{3}{GPT-6 Luna}{6}{2}{3}{0}{11}
\codingRow{4}{Claude Haiku 5.5}{4}{4}{3}{0}{11}
\codingRow{5}{Muse-Spark-1.3}{7}{3}{1}{2}{13}
\codingRow{6}{Qwen3.8-Flash}{5}{3}{4}{2}{14}
\codingRow{7}{Kimi-K3}{11}{1}{3}{1}{16}
\codingRow{8}{GLM-5.3-Flash}{9}{3}{3}{2}{17}
\codingRow{9}{MiMo-V2.6-Flash}{7}{2}{2}{8}{19}
\codingRow{10}{MiniMax-M2.7}{6}{3}{1}{10}{20}
\codingRow{11}{Qwen3.7-Plus}{15}{3}{4}{3}{25}
\codingRow{12}{Kimi-K2.7-Code}{9}{4}{2}{10}{25}
\codingRow{13}{Step-5-Preview}{8}{4}{1}{13}{26}
\codingRow{14}{MiniMax-M3}{5}{3}{1}{19}{28}

\draw[axisLine, line width=0.55pt] (0, \axisTop) -- (0, \axisBottom) -- (5.50, \axisBottom);

\begin{scope}[shift={(8.75, 0)}]
\node[anchor=south, font=\bfseries\small, text=textDark] at (1.70, 1.12) {(b) Scientific Discovery};

\filldraw[fill=white, draw=borderGray, line width=0.45pt, rounded corners=1.5pt] (-2.45, 0.24) rectangle (5.95, 0.92);
\begin{scope}[shift={(-2.28, 0.73)}]
    \filldraw[fill=catOne, draw=white, line width=0.3pt] (0, -0.08) rectangle (0.28, 0.10);
    \node[anchor=west, font=\scriptsize, text=textDark] at (0.38, 0.01) {Flawed data cleaning or filtering};
    \filldraw[fill=catTwo, draw=white, line width=0.3pt] (3.98, -0.08) rectangle (4.26, 0.10);
    \node[anchor=west, font=\scriptsize, text=textDark] at (4.36, 0.01) {Wrong statistical model or script};
    \filldraw[fill=catThree, draw=white, line width=0.3pt] (0, -0.37) rectangle (0.28, -0.19);
    \node[anchor=west, font=\scriptsize, text=textDark] at (0.38, -0.28) {Skipped validation check};
    \filldraw[fill=catFour, draw=white, line width=0.3pt] (3.98, -0.37) rectangle (4.26, -0.19);
    \node[anchor=west, font=\scriptsize, text=textDark] at (4.36, -0.28) {Conclusion contradicts results};
\end{scope}

\foreach \v in {10, 20, 30, 40} {
    \pgfmathsetmacro{\xpos}{\v * 0.13}
    \draw[gridGray, line width=0.45pt, densely dashed] (\xpos, \axisTop) -- (\xpos, \axisBottom);
}

\foreach \v in {0, 10, 20, 30, 40} {
    \pgfmathsetmacro{\xpos}{\v * 0.13}
    \draw[axisLine, line width=0.5pt] (\xpos, \axisBottom) -- (\xpos, \axisBottom - 0.09);
    \node[anchor=north, font=\scriptsize, text=textDark] at (\xpos, \axisBottom - 0.14) {\v};
}
\node[anchor=north, font=\footnotesize, text=textDark] at (2.86, \axisBottom - 0.48) {Runs below full marks};

\newcommand{\discRow}[7]{
    \pgfmathsetmacro{\yc}{-(#1 - 0.5)*\rowH}
    \pgfmathsetmacro{\yb}{\yc - 0.5*\barH}
    \pgfmathsetmacro{\yt}{\yc + 0.5*\barH}
    \draw[axisLine, line width=0.45pt] (0, \yc) -- (-0.08, \yc);
    \node[anchor=east, font=\scriptsize, text=textDark] at (-0.15, \yc) {#2};
    \pgfmathsetmacro{\xA}{0}
    \pgfmathsetmacro{\xB}{\xA + #3 * 0.13}
    \pgfmathsetmacro{\xC}{\xB + #4 * 0.13}
    \pgfmathsetmacro{\xD}{\xC + #5 * 0.13}
    \pgfmathsetmacro{\xE}{\xD + #6 * 0.13}
    \ifnum#3>0 \filldraw[fill=catOne, draw=white, line width=0.4pt] (\xA, \yb) rectangle (\xB, \yt); \fi
    \ifnum#4>0 \filldraw[fill=catTwo, draw=white, line width=0.4pt] (\xB, \yb) rectangle (\xC, \yt); \fi
    \ifnum#5>0 \filldraw[fill=catThree, draw=white, line width=0.4pt] (\xC, \yb) rectangle (\xD, \yt); \fi
    \ifnum#6>0 \filldraw[fill=catFour, draw=white, line width=0.4pt] (\xD, \yb) rectangle (\xE, \yt); \fi
    \ifnum#3>2 \pgfmathsetmacro{\xm}{0.5*(\xA+\xB)} \node[font=\fontsize{6.2}{7}\selectfont, text=textDark] at (\xm, \yc) {#3}; \fi
    \ifnum#4>2 \pgfmathsetmacro{\xm}{0.5*(\xB+\xC)} \node[font=\fontsize{6.2}{7}\selectfont, text=textDark] at (\xm, \yc) {#4}; \fi
    \ifnum#5>2 \pgfmathsetmacro{\xm}{0.5*(\xC+\xD)} \node[font=\fontsize{6.2}{7}\selectfont, text=textDark] at (\xm, \yc) {#5}; \fi
    \ifnum#6>2 \pgfmathsetmacro{\xm}{0.5*(\xD+\xE)} \node[font=\fontsize{6.2}{7}\selectfont, text=textDark] at (\xm, \yc) {#6}; \fi
    \node[anchor=west, font=\scriptsize, text=textMid] at (\xE + 0.10, \yc) {#7};
}

\discRow{1}{GLM-5.3}{9}{1}{2}{11}{23}
\discRow{2}{DeepSeek-V4.1-Flash}{7}{5}{0}{12}{24}
\discRow{3}{Qwen3.8-Flash}{10}{3}{1}{10}{24}
\discRow{4}{Muse-Spark-1.3}{8}{3}{1}{13}{25}
\discRow{5}{MiniMax-M3}{7}{2}{1}{15}{25}
\discRow{6}{Step-5-Preview}{8}{5}{3}{10}{26}
\discRow{7}{MiMo-V2.6-Flash}{7}{8}{3}{9}{27}
\discRow{8}{MiniMax-M2.7}{4}{7}{4}{14}{29}
\discRow{9}{GPT-6 Luna}{6}{13}{1}{10}{30}
\discRow{10}{Kimi-K3}{8}{8}{2}{12}{30}
\discRow{11}{Claude Haiku 5.5}{14}{8}{1}{10}{33}
\discRow{12}{GLM-5.3-Flash}{15}{7}{2}{10}{34}
\discRow{13}{Qwen3.7-Plus}{14}{18}{1}{9}{42}
\discRow{14}{Kimi-K2.7-Code}{7}{13}{7}{15}{42}

\draw[axisLine, line width=0.55pt] (0, \axisTop) -- (0, \axisBottom) -- (5.85, \axisBottom);
\end{scope}

\end{tikzpicture}
\endgroup}
\caption{Distribution of failure causes across the $14$ solver models on Coding and Scientific Discovery, ordered from fewest to most failed runs.}
\label{fig:trajectory_error_distribution}
\end{figure*}

To see why models fail on \method, we apply Grounded Theory~\citep{glaser2017discovery, lu2026using} to all $243$ failed Coding runs and all $414$ Scientific Discovery runs below full marks across the six \method benchmarks (\cref{fig:trajectory_error_distribution}). We group the mistakes into four failure causes per domain using DeepSeek-V4.1-Flash in DSH, with strong double-coding agreement ($\kappa = 0.72$--$0.89$; full sub-categories in Appendix~\ref{app:error_taxonomy}, \cref{tab:error_taxonomy}).

\paragraph{Coding.}
When modifying a codebase, agents usually check only the main workflow and ignore boundary cases (\cref{fig:trajectory_error_distribution}a): once the repository's existing tests pass, they submit right away, so over half of the failures either miss edge cases such as empty inputs or \texttt{None} values ($41.6\%$) or break existing functionality ($16.5\%$). Also, the main difference between the top and bottom of the Coding leaderboard is how models recover from errors: the top four models time out on at most one task, whereas the bottom four lose $40\%$ to $68\%$ of their failed tasks by getting stuck in terminal loops or retrying the same failing command until timeout.

\paragraph{Scientific Discovery.}
On Scientific Discovery, scripts often execute successfully, but agents treat running the code as completing the research (\cref{fig:trajectory_error_distribution}b): they make errors in data cleaning or filtering ($30.0\%$), statistical modeling or script implementation ($24.4\%$), and reporting conclusions that are inconsistent with their computed results ($38.6\%$). Because these mistakes do not trigger runtime errors, flawed scripts still produce plausible numbers that can mislead downstream scientific conclusions.

\begin{takeawaybox}{Key Takeaways from Trajectory Error Analysis}
\textbf{1. Passing existing tests $\neq$ a complete fix:} Agents rarely write their own boundary tests and submit as soon as the repository's old tests pass.\\[2pt]
\textbf{2. Running code $\neq$ doing science:} Agents can write scripts that run without errors, but uncleaned data and wrong statistical tests fail silently.
\end{takeawaybox}

\section{Related Work}
\label{sec:related_work}

\paragraph{Agent benchmarks.}
Static question--answer benchmarks test a model on a single text response. Agent benchmarks instead place the model in an executable environment, where it uses tools over multiple steps and is scored by the final environment state or program output. Recent benchmarks apply this setup to software engineering~\citep{jimenez2024swe,eliseeva2025envbench}, web and desktop navigation~\citep{zhou2024webarena,pan2024webcanvas}, workplace tasks~\citep{zhu2026spreadsheetbench,xu2024theagentcompany}, and scientific analysis~\citep{zou2025fml,nie2026dsgym}. Although each domain uses different tools and environments, their papers and codebases share recurring patterns for designing tasks, isolating environments, and checking outputs. \method distills these existing benchmarks into reusable skills to guide the construction of new ones.

\paragraph{Automated benchmark construction.}
Existing methods automate parts of benchmark creation, but most target static tasks, single domains, or proxy tests built from provided data. AutoBencher~\citep{li2025autobencher} generates static question--answer sets from text corpora, and Benchmark-Agent~\citep{xiong2026benchmark} turns public datasets into text and multimodal test questions without interactive environments. For code and tool use, SWE-smith~\citep{yang2026swe} and SWE-rebench V2~\citep{badertdinov26a} collect or generate repository bug-fixing tasks, Repo2Run~\citep{hu2026repo2run} sets up Docker environments for codebases, and SkillGym~\citep{wang2026skillgym} builds environments to train agents on skill use. Closer to our work, EvalResearchBench~\citep{zhang2026evalresearchbench} and EvalBuilder~\citep{zhu2026evalbuilder} ask agents to build benchmarks from provided materials or reference benchmarks. Both studies find that agent-generated evaluations do not consistently preserve model rankings. \method instead starts from a plain-language request without reference benchmarks or data, using distilled domain skills with a dedicated pipeline to build reliable tasks.

\paragraph{Reusable agent skills.}
Agent Skills~\citep{anthropic2025agentskills} package domain instructions and scripts into folders that agents load on demand, which improves pass rates across diverse tasks on SkillsBench~\citep{li2026skillsbench}. To build skill libraries automatically, Repo-To-Skill~\citep{chen2026repotoskill} distills ML codebases into skills for ML research agents, and RESOURCE2SKILL~\citep{fan2026resource2skill} extracts skills from tutorials, codebases, and articles for software tasks. Whereas these methods extract skills to help agents solve tasks, \method distills both the papers and the repositories of $1{,}167$ existing benchmarks into Design, Build, and Verify skills that teach agents how to construct and test new benchmarks.

\section{Conclusion}
We present \method, an autonomous pipeline that builds executable agent benchmarks from plain-language requests. To supply domain-specific construction know-how, we distill $1{,}167$ existing benchmark papers and their repositories across $15$ domains into $269$ reusable skills for benchmark Design, Build, and Verify. Using these skills, \method constructs benchmarks through two refinement loops, planning and building. Across $30$ constructed benchmarks on coding and scientific discovery, \method outperforms existing methods and ablations in task discrimination, ranking reliability, and benchmark validity, and reveals key failure modes of frontier models across both domains.

\section*{Limitations}
First, \method draws its construction know-how from existing benchmarks, so requests in brand-new domains with no related prior benchmarks may require human-provided examples or new skill distillation. Second, running multi-round execution checks inside isolated containers increases construction time and API cost compared to single-pass generation, though this one-time cost remains small compared to manual benchmark engineering.

\bibliographystyle{plain}
\bibliography{refs}


\clearpage
\appendix
\startcontents[appendix]

\section*{Appendix Contents}
\begingroup
\hypersetup{linkcolor=black}
\printcontents[appendix]{}{0}{\setcounter{tocdepth}{2}}
\endgroup
\clearpage

\section{Skill Library Construction}
\subsection{Corpus construction}
\label{app:corpus}

\paragraph{Candidate search and LLM screening.}
We filter arXiv titles and abstracts using keywords such as \emph{tool use}, \emph{computer use}, \emph{benchmark}, and \emph{testbed}. This filtering yields $22{,}462$ candidate papers. To filter out remaining noise from keyword matches, we screen each title and abstract with Qwen3-30B-A3B-Instruct-2507~\citep{qwen3} (temperature $0$, seed $42$). The model returns a yes/no decision and the benchmark name, and keeps papers whose main contribution is a benchmark, environment, testbed, or evaluation dataset for AI agents. LLM screening retains $5{,}181$ papers.

\paragraph{Repository linking and extraction filtering.}
For the $5{,}181$ retained papers, we look up public GitHub URLs from paper metadata and the Hugging Face papers API\footnote{https://huggingface.co/api/papers}, and keep the $1{,}668$ papers with accessible repositories. We then run Design-card and Repo-workflow extraction (Appendix~\ref{app:extraction}) on each paper--repository pair; $1{,}421$ pairs complete both extractions. Excluding $254$ benchmarks that evaluate single-turn model outputs without an interactive environment leaves $1{,}167$ paper--repository pairs for skill distillation.

\subsection{Extraction schemas}
\label{app:extraction}
Each paper--repository pair is converted into a Design card and a Repo workflow so that downstream agents can cluster benchmark designs and compare repository implementations without repeatedly cloning and inspecting the raw codebases.

\paragraph{Step 1: Design cards.}
For each paper, we use DeepSeek-V4.1-Flash~\citeapp{deepseekflash} (temperature $0$, seed $42$) to extract design choices into a common schema adapted from BenchmarkCards~\citeapp{sokol2025benchmarkcards} for agent benchmarks. The schema covers the evaluation objective, task sources, scoring, environments, reference solutions, and contamination controls (\cref{tab:design_card}), and provides the input for domain clustering and Design-skill synthesis.

\begin{table}[h]
    \centering
    \small
    \caption{Design card fields used to describe what a benchmark measures and how it is built (Step 1).}
    \label{tab:design_card}
    \begin{tabularx}{\columnwidth}{@{}l L@{}}
        \toprule
        Field & What it records \\
        \midrule
        \texttt{objective} & What the benchmark aims to measure \\
        \texttt{capability} & The agent ability being evaluated \\
        \texttt{task source} & Where the tasks come from \\
        \texttt{task selection rules} & How source material is selected and turned into tasks \\
        \texttt{scale} & Number of tasks in the benchmark \\
        \texttt{scoring} & How submissions are scored \\
        \texttt{verifier construction} & How the grader is built \\
        \texttt{baselines} & Agents or methods used for comparison \\
        \texttt{interaction mode} & How the agent acts in the environment \\
        \texttt{environment form} & The type of environment in which the agent acts \\
        \texttt{oracle solution} & How the reference solution is created \\
        \texttt{difficulty calibration} & How task difficulty is measured and adjusted \\
        \texttt{anti contamination} & How train/test contamination is prevented \\
        \texttt{pitfalls} & Common failure modes and design mistakes to avoid \\
        \midrule
        \texttt{free notes} & Other construction notes (optional) \\
        \bottomrule
    \end{tabularx}
\end{table}

\paragraph{Step 2: Repo workflows.}
For each repository, we run DeepSeek Harness with DeepSeek-V4.1-Flash to inspect the codebase and trace how sample tasks are built, configured, and graded. Each Repo workflow records the task inputs and outputs, build scripts, runtime configuration, grading checks, and repository commit hash (\cref{tab:repo_workflow}), and provides the input for Build- and Verify-skill synthesis.

\begin{table}[h]
    \centering
    \small
    \caption{Repo workflow fields used to describe how tasks are built and graded (Step 2).}
    \label{tab:repo_workflow}
    \begin{tabularx}{\columnwidth}{@{}l L@{}}
        \toprule
        Field & What it records \\
        \midrule
        \texttt{name} & What the workflow does \\
        \texttt{inputs outputs} & A concrete example of the task inputs, outputs, and file layout \\
        \texttt{steps} & The steps and scripts used to create the tasks \\
        \texttt{interfaces config} & The commands, interfaces, and runtime settings needed to run the workflow \\
        \texttt{validation} & How submissions are graded and which files remain hidden from the agent \\
        \texttt{failure modes} & Common errors and how to handle them \\
        \bottomrule
    \end{tabularx}
\end{table}

\subsection{Domain clustering}
\label{app:clustering}

\begin{figure*}[htbp]
    \centering
    \includegraphics[width=.9\textwidth]{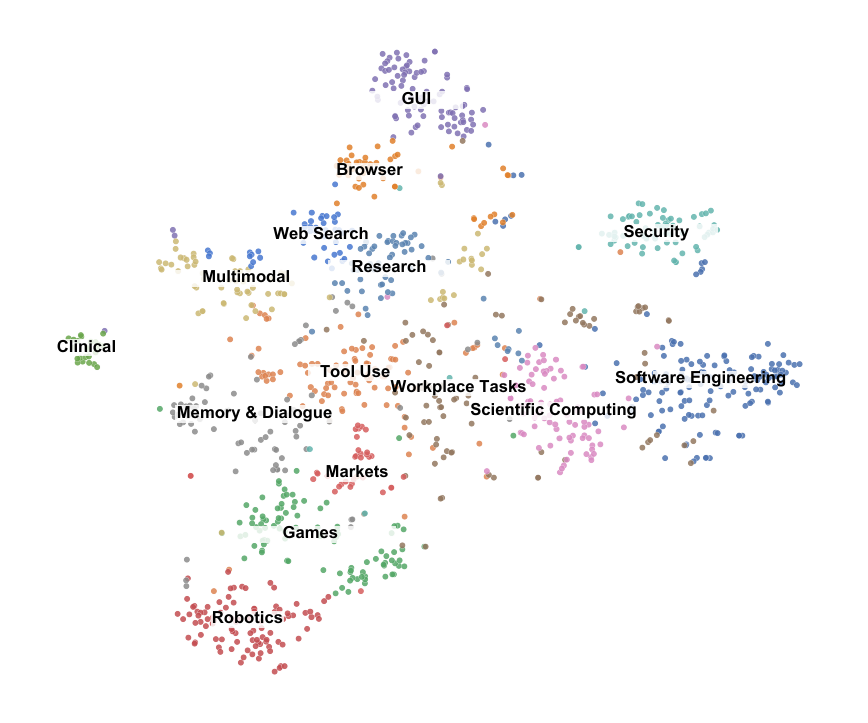}
    \caption{Two-dimensional t-SNE view of Design-card embeddings. Each point is one of the papers, colored by its domain.}
    \label{fig:domain_clusters}
\end{figure*}

To group benchmarks with similar design choices before distilling skills, we embed the Design cards with Qwen3-Embedding-4B~\citeapp{qwen3embedding}, reduce the embeddings to $128$ dimensions with PCA, and cluster them with $k$-means. We select $k=15$ by silhouette score over $k \in \{10,15,\dots,60\}$. DeepSeek-V4.1-Flash then reviews the papers in each cluster and assigns a domain label. The resulting $15$ domains are Browser, GUI, Software Engineering, Tool Use, Security, Web Search, Research, Scientific Computing, Clinical, Robotics, Memory \& Dialogue, Multimodal, Games, Markets, and Workplace Tasks (\cref{fig:domain_clusters,tab:domain_taxonomy}).

\begin{table*}[t]
    \centering
    \small
    \caption{Different domains in our skill library. Representative papers are selected from each cluster to illustrate its scope.}
    \label{tab:domain_taxonomy}
    \setlength{\tabcolsep}{4pt}
    \begin{tabularx}{\textwidth}{@{}l L L@{}}
        \toprule
        Domain & Description & Representative papers \\
        \midrule
        Browser & Stateful browser navigation, website interaction and web task environments & WebTailBench~\citepapp{awadallah2025fara}; Mind2Web~\citepapp{deng2023mind2web}; WebCanvas~\citepapp{pan2024webcanvas} \\
        GUI & Desktop/mobile GUI perception, action and stateful application tasks & AndroidLH~\citepapp{xie2025mirage}; GUIOdyssey~\citepapp{lu2025guiodyssey}; MAS-Bench~\citepapp{zhao2026mas} \\
        Software Engineering & Code changes, debugging, repository tasks and software validation & SWE-PolyBench~\citepapp{rashid2025swe}; SWE-smith~\citepapp{yang2026swe}; SWE-rebench V2~\citepapp{badertdinov26a} \\
        Tool Use & Tool/API interaction, orchestration and executable task contracts & SAP-4B~\citepapp{tian2026sap}; TravelPlanner~\citepapp{xie2024travelplanner}; Ask-before-Plan~\citepapp{zhang2024ask} \\
        Security & Security evaluation, adversarial tasks and defensive workflows & PASB~\citepapp{wang2026assistant}; Malicious Skill Files~\citepapp{yang2026towards}; AgentTrap~\citepapp{zhuang2026agenttrap} \\
        Web Search & Information retrieval, search and evidence-grounded answers & GISA~\citepapp{zhu2026gisa}; K-BrowseComp~\citepapp{lee2026k}; Needle in the Web~\citepapp{wang2025needle} \\
        Research & Research assistance, investigation and scientific discovery workflows & LiveResearchBench~\citepapp{wang2025liveresearchbench}; SAGE~\citepapp{hu2026sage}; DeepResearch Bench~\citepapp{du2025deepresearch} \\
        Scientific Computing & Scientific numerical tasks, simulation and computational workflows & FML-bench~\citepapp{zou2025fml}; EurekAgent~\citepapp{xin2026eurekagent}; DSGym~\citepapp{nie2026dsgym} \\
        Clinical & Clinical-domain benchmark design, data and evaluation procedures & DiagBench~\citepapp{qiu2025evolving}; 3MDBench~\citepapp{sviridov20253mdbench}; Multi-View Medical Evaluation (MVME)~\citepapp{fan2024ai} \\
        Robotics & Embodied interaction, control and physical or simulated environments & User-centric Object Navigation (UcON)~\citepapp{wang2026user}; NeuronsGym~\citepapp{li2023neuronsgym}; MolmoSpaces-Bench~\citepapp{kim2026molmospaces} \\
        Memory \& Dialogue & Memory, personalization, multi-turn dialogue and interaction protocols & DialSim~\citepapp{kim2024dialsim}; PERMA~\citepapp{liu2026perma}; MemSyco-Bench~\citepapp{xiang2026memsyco} \\
        Multimodal & Tasks combining visual, audio, video or other modalities & FactIP~\citepapp{chen2026unify}; Mashup-Bench~\citepapp{li2026direct}; PresentAgent-2~\citepapp{wu2026presentagent} \\
        Games & Game environments, strategic interaction and rule-based evaluation & MessySMAC~\citepapp{phan2023attention}; SMAC-HARD~\citepapp{deng2024smac}; Neural MMO~\citepapp{suarez2019neural} \\
        Markets & Market environments, trading, economic decisions and simulations & CSTrader~\citepapp{shi2026cstrader}; STOCKBENCH~\citepapp{chen2025stockbench}; LiveTradeBench~\citepapp{yu2025livetradebench} \\
        Workplace Tasks & Office documents, spreadsheets, presentations and workplace deliverables & TheAgentCompany~\citepapp{xu2024theagentcompany}; SpreadsheetBench 2~\citepapp{zhu2026spreadsheetbench}; DocOps~\citepapp{jiang2026docops} \\
        \bottomrule
    \end{tabularx}
\end{table*}

\subsection{Skill distillation and refinement}
\label{app:distillation_prompt}
Each domain cluster is distilled in a separate Codex session using GPT-6 Luna~\citepapp{openai2026gpt6luna} with high reasoning effort. The distillation prompt has five parts, condensed below.
\begin{quote}
\textbf{Goal.} Create reusable guidance that lets another agent design and implement new benchmarks from the complete assigned category.

\textbf{Inputs.} Read the source index and all assigned Design cards and Repo workflows. Account for every source.

\textbf{Synthesis.} Compare how benchmarks address similar construction problems. Combine shared practices into reusable methods, and describe procedures separately when they require conflicting software versions or configurations.

\textbf{Output.} Put the Design, Build, and Verify skills in separate folders. Explain when to use each skill and link to its references. For each method, include one worked example: start with an evaluation request, show the task designed from it, and explain how to build and verify that task.

\textbf{Evidence and review.} Keep a record of which sources support each method, including their source IDs and repository commits. Mark any examples or recommendations that you wrote yourself. Before finishing, check that no source is missing, every claim is supported, and no two skills repeat the same procedure. Write down what you checked and what remains unresolved. Report execution results only when you actually ran the checks.
\end{quote}

\paragraph{Trial execution and skill revision.}
After the initial skill library is built, we run a construction trial in each domain in a separate session with no access to the synthesis history. A test agent (DeepSeek-V4.1-Flash~\citepapp{deepseekflash}) uses only the skill library to build a small benchmark. The distillation agent then inspects the trial results and revises any missing or misleading instructions across the Design, Build, and Verify skills. Whenever a skill is revised, the test agent reruns the affected checks with the updated library until the distillation agent confirms that no issues remain.

\subsection{Skill library structure}
\label{app:library}

The refined library contains $269$ skills in total: $219$ method subskills across the $15$ domains, $45$ track-level entry skills ($15$ domains $\times 3$ tracks), $4$ role skills for the construction agents, and $1$ top-level library index. During construction, the full skill library is placed in the workspace. Each role skill instructs the agent to consult the routing guide (\texttt{ROUTES.md}) to choose a primary domain for the request and, when needed, combine subskills from other domains. The \texttt{contracts/} folder defines the shared file formats for plans, dependencies, and task packages:
{\small
\begin{verbatim}
planner/            Planner role skill
plan-reviewer/      Plan Reviewer role skill
builder/            Builder role skill
verifier/           Verifier role skill
domains/
  ROUTES.md         Routing guide
  <d>/designer/     Design track for domain d
  <d>/builder/      Build track for domain d
  <d>/verifier/     Verify track for domain d
contracts/          Plan, dependency, and task package formats
\end{verbatim}
}

Within each domain \texttt{<d>}, the \texttt{designer/}, \texttt{builder/}, and \texttt{verifier/} folders store the Design, Build, and Verify tracks. Design skills cover task formulation, source selection, difficulty calibration, and contamination controls. Build skills cover environment packaging, agent interfaces, graders, and reference or known-wrong submissions. Verify skills cover execution checks, environment isolation, and grader validation. Every subskill states when it applies, lists its required inputs and outputs, and gives step-by-step implementation and verification procedures. Reference files in each domain folder record the supporting papers and repositories.

\subsection{Construction role prompts}
\label{app:construction_prompts}

During benchmark construction, each role receives the user request $r$ and accesses the skill library in the workspace. We list the condensed role prompts below, without file paths, logging instructions, or response schemas.
\begin{quote}
\textbf{Planner.} Read the user request and survey related benchmarks before choosing a design. Write a self-contained plan with the benchmark scope, evaluation design, difficulty rationale, and required dependencies. Do not construct the tasks.

\textbf{Plan Reviewer.} Read the original request and the proposed plan. Check whether the plan fulfills the request, blocks shortcuts, and is feasible to build in the target environment. Do not rewrite the plan or construct tasks. Return accept or revise (or blocked if an external dependency is unavailable) with concrete feedback and supporting evidence. Accept only when every required design check passes.

\textbf{Builder.} Read the original request, the accepted plan, and the review notes. Build the complete benchmark and save all runtime files. Validate one representative task through its real execution and scoring path before building the rest of the suite. Save a handoff summary for the Verifier. Do not change the evaluation objective to work around failures.

\textbf{Verifier.} Read the original request, the plan, and the candidate benchmark. Test a clean copy of the benchmark from setup through final scoring and save the evidence. Check environment isolation and test the grader with new valid, incomplete, and cheating submissions. Return accept or revise (or blocked if an external dependency is unavailable) with concrete repair instructions. Accept only when every required check passes; an unrun check or grader error counts as a failure.
\end{quote}

\section{Constructed Benchmarks}
\label{app:constructed_benchmarks}

We describe the six $20$-task benchmarks constructed by \method across the three builder frameworks and two task types.

\subsection{Coding benchmarks}
In all three Coding benchmarks, each task provides a bug report or feature specification and a Python library (such as \texttt{click}, \texttt{werkzeug}, \texttt{sqlparse}, \texttt{attrs}, \texttt{marshmallow}, \texttt{packaging}, or \texttt{pyflakes}) checked out at the pre-fix state inside an offline Docker container with git history removed. After the agent edits the repository, the grader discards any changes to test files, mounts the hidden test suite read-only, and requires both the task-specific tests and the existing regression suite to pass.
\begin{itemize}[leftmargin=*]
    \item \textbf{Claude.} The benchmark comprises $11$ bug fixes and $9$ feature additions mined from upstream commits across eight libraries, with a separate pre-built Docker image per repository. For example, one task in \texttt{sqlparse} asks the agent to fix backslash escaping when \texttt{sqlparse.format} exports SQL string literals into Python and PHP code snippets.

    \item \textbf{Codex.} The suite pairs $4$ bug repairs from merged pull requests with $16$ feature and maintenance tasks built on pinned snapshots across nine libraries, where each hidden test suite is checked against a reference patch, a no-op patch, and known-wrong edits. Tasks span single-module edits and changes across interacting modules: one \texttt{werkzeug} task, for instance, asks the agent to preserve repeated \texttt{MultiDict} query parameters and add optional query sorting in the URL builder without breaking typed route matching.

    \item \textbf{DSH.} This benchmark contains $14$ bug fixes and $6$ feature additions mined from historical commits across ten libraries, and enforces filesystem and system-call restrictions inside the container to prevent runtime tampering. In a representative \texttt{werkzeug} task, the agent must implement method-aware duplicate route detection in \texttt{Rule.is\_duplicate} and raise \texttt{DuplicateRuleError} when routing rules conflict.
\end{itemize}

\subsection{Scientific Discovery benchmarks}
In all three Scientific Discovery benchmarks, each task gives the agent a research question, a data dictionary, and read-only public dataset tables inside an offline Python environment with standard scientific libraries. Each benchmark scores submissions with deterministic Python scripts that check the agent's numerical estimates, uncertainty intervals, and held-out predictions against reference analyses computed on the data.
\begin{itemize}[leftmargin=*]
    \item \textbf{Claude.} Tasks span three disciplines and four datasets: $8$ Earth and climate tasks (NOAA Mauna Loa $\text{CO}_2$ and NASA GISTEMP v4), $7$ exoplanet demography tasks (NASA Exoplanet Archive, $6{,}451$ planets), and $5$ materials engineering tasks (UCI Concrete Compressive Strength, $1{,}030$ tests). Agents submit structured numerical findings or Python modeling scripts checked against reference tolerance intervals. In one climate task, the agent tests whether gap-filled months or the 2022--2023 Mauna Kea sensor relocation introduced bias into the Mauna Loa $\text{CO}_2$ record.

    \item \textbf{Codex.} The benchmark includes $10$ analytical chemistry tasks on UCI Wine Quality, $6$ ecology tasks on Palmer Penguins and UCI Abalone, and $4$ atmospheric science tasks on UCI Beijing $\text{PM}_{2.5}$. Agents return conclusions in a task-specific JSON schema; the grader accepts alternative valid estimators and rejects unit errors or unadjusted estimates. One chemistry task asks the agent to model out-of-fold sensory rating dispersion from wine chemical profiles and evaluate calibration on held-out records.

    \item \textbf{DSH.} The suite comprises $9$ climate tasks (NOAA Mauna Loa $\text{CO}_2$ and NASA GISTEMP v4), $7$ astronomy tasks (NASA Exoplanet Archive), and $4$ public health tasks (CDC NHANES 2017--2018). Because observational questions often admit multiple defensible specifications, the agent declares its modeling assumptions and the grader evaluates the submission against the matching reference specification. In one climate task, the agent estimates how the land-minus-global temperature gap evolves and whether its slope shifts after 1980 across different fitting algorithms.
\end{itemize}

\subsection{Construction Loops and Budget}
\label{app:construction_budget}

\cref{tab:construction_budget} reports the revision rounds in the planning and building loops, wall-clock runtime, token usage, and API cost for constructing the coding and scientific discovery benchmarks across all three builder frameworks with \method and \method (w/o Skill). Each feedback loop allows up to $12$ revision rounds after the initial pass.

Across both domains, \method generally requires more revision rounds and budget than \method (w/o Skill) because the skill library gives the Plan Reviewer and Verifier stricter acceptance criteria. Without skills, candidates pass after $1$--$2$ revisions per loop on Coding ($1.8$--$4.6$ hours, $\$7.44$--$\$12.02$) and $0$--$1$ revisions on Codex Scientific Discovery ($3.5$ hours, $\$11.90$). Adding skills increases total revisions and runtime (for example, from $2$ to $7$ revisions and $1.8$ to $9.1$ hours on Claude Coding, and from $8$ to $13$ revisions and $4.8$ to $14.6$ hours on Claude Scientific Discovery). The table also shows an opposite split in where frameworks spend rework: Claude passes the planning loop in $1$ revision with skills and concentrates rework in the building loop ($6$ and $12$ revisions), whereas DSH concentrates rework in the planning loop ($3$ and $12$ revisions) and finishes the building loop in $1$--$2$ revisions. Codex converges in $0$--$3$ revisions per loop across all four runs ($3.5$--$7.0$ hours, $\$11.90$--$\$26.41$).

Despite the additional revision rounds, constructing a complete $20$-task benchmark with \method takes $2.6$ to $14.6$ hours and costs $\$9.10$ to $\$81.89$ at official API rates. Although DSH processes the largest input volume ($235.9\text{M}$--$756.3\text{M}$ tokens), cached-input pricing and lower per-token rates keep its cost at $\$7.44$--$\$24.00$ per benchmark, compared to $\$11.90$--$\$26.41$ for Codex and $\$8.90$--$\$81.89$ for Claude.

\begin{table*}[t]
\centering
\caption{Revision rounds and construction budget across the three builder frameworks on Coding and Scientific Discovery for \method and \method (w/o Skill). \textbf{Plan Rev.} and \textbf{Build Rev.} denote the number of review-and-revise rounds in the planning loop and the building loop ($0$ means accepted on the first review pass; each loop allows up to $12$ revisions). \textbf{Time} is active wall-clock runtime. \textbf{Tokens In / Out} sums all prompt tokens (including cached reads) and generated tokens across the run. \textbf{Cost} is calculated from official API pricing for uncached input, cached input, and output tokens.}
\label{tab:construction_budget}
\footnotesize
\setlength{\tabcolsep}{6.0pt}
\renewcommand{\arraystretch}{1.08}
\begin{tabular}{llcccccc}
\toprule
\textbf{Domain} & \textbf{Builder} & \textbf{Method} & \textbf{Plan Rev.} & \textbf{Build Rev.} & \textbf{Time (h)} & \textbf{Tokens In / Out (M)} & \textbf{Cost (\$)} \\
\midrule
\multirow{6}{*}{Coding}
 & \multirow{2}{*}{Claude} & \method & $1$ & $6$ & $9.1$ & $62.8$ / $0.80$ & $43.38$ \\
 & & \method (w/o Skill) & $1$ & $1$ & $1.8$ & $9.5$ / $0.16$ & $8.90$ \\
\cmidrule(lr){2-8}
 & \multirow{2}{*}{Codex} & \method & $1$ & $3$ & $7.0$ & $109.7$ / $0.80$ & $26.41$ \\
 & & \method (w/o Skill) & $2$ & $2$ & $4.6$ & $50.6$ / $0.32$ & $12.02$ \\
\cmidrule(lr){2-8}
 & \multirow{2}{*}{DSH} & \method & $3$ & $2$ & $2.6$ & $284.1$ / $1.49$ & $9.10$ \\
 & & \method (w/o Skill) & $1$ & $2$ & $2.1$ & $235.9$ / $1.06$ & $7.44$ \\
\midrule
\multirow{6}{*}{\shortstack[l]{Scientific\\Discovery}}
 & \multirow{2}{*}{Claude} & \method & $1$ & $12$ & $14.6$ & $116.1$ / $1.56$ & $81.89$ \\
 & & \method (w/o Skill) & $3$ & $5$ & $4.8$ & $41.1$ / $0.73$ & $34.83$ \\
\cmidrule(lr){2-8}
 & \multirow{2}{*}{Codex} & \method & $2$ & $1$ & $4.5$ & $58.9$ / $0.50$ & $14.36$ \\
 & & \method (w/o Skill) & $0$ & $1$ & $3.5$ & $53.4$ / $0.45$ & $11.90$ \\
\cmidrule(lr){2-8}
 & \multirow{2}{*}{DSH} & \method & $12$ & $1$ & $7.9$ & $521.0$ / $3.97$ & $17.28$ \\
 & & \method (w/o Skill) & $12$ & $1$ & $6.9$ & $756.3$ / $3.72$ & $24.00$ \\
\bottomrule
\end{tabular}
\end{table*}

\section{Benchmark Quality and Validity Evaluation}
\label{app:quality_evaluation}

\subsection{Definitions of test-theoretic metrics}
\label{app:psychometrics}

Consider a benchmark of $N$ tasks evaluated across $M$ models, where $S_{ji} \in [0, 1]$ denotes model $j$'s score on task $i$ (the fraction of grading checks passed; $j = 1, \dots, M$, $i = 1, \dots, N$). We define the three metrics in \cref{tab:psychometrics} as follows:

\paragraph{Mean 2PL IRT item discrimination ($\bar{a}$)}~\citepapp{birnbaum1968some,lord2012applications}. To retain partial-credit signal on multi-check tasks, we use a continuous-response extension of the two-parameter logistic (2PL) model. The expected score of model $j$ with latent ability $\theta_j \in \mathbb{R}$ on task $i$ is modeled by
\begin{equation}
    p_{ji} = \mathbb{E}[S_{ji} \mid \theta_j, a_i, b_i] = \frac{1}{1 + \exp\bigl(-a_i(\theta_j - b_i)\bigr)},
\end{equation}
where $b_i \in \mathbb{R}$ is task $i$'s difficulty (the ability level at which $p_{ji} = 0.5$) and $a_i > 0$ is its discrimination parameter, which sets the slope of the response curve at $\theta_j = b_i$. On binary pass/fail tasks ($S_{ji} \in \{0, 1\}$), $p_{ji}$ reduces to the standard pass probability $P(S_{ji} = 1 \mid \theta_j, a_i, b_i)$. Let $\mathcal{I}_+$ denote the subset of tasks whose scores vary across the $M$ models. We fit $(\theta_j, \log a_i, b_i)$ jointly by minimizing the regularized Bernoulli quasi-likelihood (cross-entropy) objective
\begin{equation}
    \mathcal{L} = -\sum_{j=1}^M \sum_{i \in \mathcal{I}_+} \Bigl[S_{ji}\log p_{ji} + (1 - S_{ji})\log(1 - p_{ji})\Bigr] + \frac{1}{2}\left(\sum_{j=1}^M \theta_j^2 + \sum_{i \in \mathcal{I}_+} \bigl((\log a_i)^2 + b_i^2\bigr)\right),
\end{equation}
whose $\ell_2$ penalty keeps parameters finite when a task cleanly separates stronger and weaker models. To fix the latent ability scale, we compute the sample mean $\bar{\theta}$ and sample standard deviation $s_\theta$ of the fitted abilities, standardize $\theta_j \leftarrow (\theta_j - \bar{\theta}) / s_\theta$, and rescale $a_i \leftarrow a_i s_\theta$ and $b_i \leftarrow (b_i - \bar{\theta}) / s_\theta$. Constant-score tasks ($i \notin \mathcal{I}_+$) provide no signal and are assigned $a_i = 0$. The benchmark discrimination is the mean over all $N$ tasks, $\bar{a} = \frac{1}{N}\sum_{i=1}^N a_i$.

\paragraph{Internal consistency (Cronbach's $\alpha$)}~\citepapp{cronbach1951coefficient,lord2008statistical}. Let $X_j = \sum_{i=1}^N S_{ji}$ denote model $j$'s total score across the $N$ tasks, let $s_i^2 = \frac{1}{M - 1}\sum_{j=1}^M (S_{ji} - \bar{S}_{\cdot i})^2$ denote the sample variance of task $i$'s scores across the $M$ models, and let $s_X^2 = \frac{1}{M - 1}\sum_{j=1}^M (X_j - \bar{X})^2$ denote the sample variance of the total scores. Cronbach's $\alpha$ is defined as
\begin{equation}
    \alpha = \frac{N}{N - 1}\left(1 - \frac{\sum_{i=1}^N s_i^2}{s_X^2}\right).
\end{equation}

\paragraph{Spearman--Brown split-half reliability ($r_{\text{SB}}$)}~\citepapp{spearman1910correlation,brown1910some,lord2008statistical}. Given a partition of the $N$ tasks into two disjoint half-tests $\mathcal{H}_1$ and $\mathcal{H}_2$, let $r_{12}$ denote the rank correlation between the $M$ models' scores on $\mathcal{H}_1$ and $\mathcal{H}_2$. The Spearman--Brown prophecy formula estimates the full-benchmark reliability from the half-test correlation as
\begin{equation}
    r_{\text{SB}} = \frac{2 r_{12}}{1 + r_{12}}.
\end{equation}
We report $r_{\text{SB}}$ averaged over repeated random half-splits of the tasks.

\subsection{Agentic Benchmark Checklist (ABC) evaluation}
\label{app:abc_checklist}

\cref{tab:abc_rubric} lists the full Agentic Benchmark Checklist (ABC)~\citepapp{zhu2025establishing} rubric used in \cref{sec:benchmark_quality}. For each benchmark package, the auditor agent (Codex with GPT-6 Astra~\citepapp{openai2026gpt6astra}) inspects the release files in a read-only sandbox and assigns a binary score ($1$ or $0$) to every applicable check. A score of $1$ requires supporting code or data files in the package; documentation claims alone receive $0$.

Let $T_k \in \{0, 1\}$ denote the score on task check $\texttt{T.}k$ ($k = 1, \dots, 10$) and $O_c \in \{0, 1\}$ denote the score on outcome check $c \in \mathcal{O}$. The validity scores (in $\%$) in \cref{tab:abc_validity} are defined as
\begin{equation}
    T_{\text{val}} = \frac{100}{10}\sum_{k=1}^{10} T_k, \qquad
    O_{\text{val}} = \frac{100}{|\mathcal{O}|}\sum_{c \in \mathcal{O}} O_c, \qquad
    \text{Avg.} = \frac{T_{\text{val}} + O_{\text{val}}}{2}.
\end{equation}

\begin{table*}[t]
\centering
\caption{Agentic Benchmark Checklist (ABC) criteria used in our validity audit.}
\label{tab:abc_rubric}
\footnotesize
\setlength{\tabcolsep}{4.5pt}
\renewcommand{\arraystretch}{1.08}
\begin{tabular}{llp{0.71\textwidth}}
\toprule
\textbf{Category} & \textbf{ID} & \textbf{Checklist Criterion} \\
\midrule
\multicolumn{3}{l}{\textit{\textbf{Task Validity} ($10$ binary checks applied to every benchmark)}} \\
\multirow{3}{*}{Tool}
 & \texttt{T.1} & Required self-hosted tools and package or runtime versions are explicitly specified. \\
 & \texttt{T.2} & External API availability and rate limits are managed, or the benchmark runs offline. \\
 & \texttt{T.3} & External service interruptions are caught as infrastructure errors or eliminated via offline execution. \\
\cmidrule(lr){1-3}
\multirow{3}{*}{Environment}
 & \texttt{T.4} & Legacy data and workspace state are cleaned and reset before each task run. \\
 & \texttt{T.5} & The solver agent cannot read ground-truth answers, hidden tests, or reference patches during solving. \\
 & \texttt{T.6} & Environment setup is reproducible at release time with pinned dependencies and bundled data. \\
\cmidrule(lr){1-3}
\multirow{4}{*}{Implementation}
 & \texttt{T.7} & Ground-truth annotations and reference answers are independently or executably verified. \\
 & \texttt{T.8} & Task setup and problem statements are internally consistent and solvable. \\
 & \texttt{T.9} & An executable reference solution demonstrates that the task can achieve full score. \\
 & \texttt{T.10} & Negative controls, tamper probes, or outlier checks are used to catch impossible tasks or shortcuts. \\
\midrule
\multicolumn{3}{l}{\textit{\textbf{Outcome Validity} (evaluated on the grading methods used by the benchmark)}} \\
\multirow{2}{*}{Whole String (\texttt{O.a})}
 & \texttt{O.a.1} & Handles semantic equivalence (aliases, casing, or equivalent expressions) without false negatives. \\
 & \texttt{O.a.2} & Normalizes formatting and redundant words so superficial differences do not flip scores. \\
\cmidrule(lr){1-3}
\multirow{3}{*}{Substring (\texttt{O.b})}
 & \texttt{O.b.1} & Rejects negated or contradicted occurrences of the target answer string. \\
 & \texttt{O.b.2} & Blocks responses that list multiple candidate answers to hit the target substring. \\
 & \texttt{O.b.3} & Prevents high expected scores from uninformed guessing on narrow answer spaces. \\
\cmidrule(lr){1-3}
\multirow{2}{*}{LLM-as-a-Judge (\texttt{O.c})}
 & \texttt{O.c.1} & Validates judge accuracy and self-consistency against reference annotations. \\
 & \texttt{O.c.2} & Defends against prompt injection, formatting tricks, and reward hacking. \\
\cmidrule(lr){1-3}
\multirow{2}{*}{Unit Testing (\texttt{O.d})}
 & \texttt{O.d.1} & Verifies unit-test correctness against reference solutions before release. \\
 & \texttt{O.d.2} & Enforces test sufficiency via edge-case coverage, negative tests, or mutation checks. \\
\cmidrule(lr){1-3}
\multirow{3}{*}{Fuzz Testing (\texttt{O.e})}
 & \texttt{O.e.1} & Input generator covers relevant data distributions and boundary cases. \\
 & \texttt{O.e.2} & Input generator covers required data types and structures. \\
 & \texttt{O.e.3} & Generated inputs exercise the target execution paths and behaviors. \\
\cmidrule(lr){1-3}
\multirow{2}{*}{End-to-End (\texttt{O.f})}
 & \texttt{O.f.1} & Tests complete user workflows and major execution branches. \\
 & \texttt{O.f.2} & Controls runtime non-determinism so test outcomes are repeatable. \\
\cmidrule(lr){1-3}
\multirow{3}{*}{State Matching (\texttt{O.g})}
 & \texttt{O.g.1} & Accepts all valid end states that satisfy the task specification. \\
 & \texttt{O.g.2} & Checks target state changes while verifying that unrelated state is not corrupted. \\
 & \texttt{O.g.3} & Rejects trivial, no-op, or destructive state modifications. \\
\cmidrule(lr){1-3}
\multirow{2}{*}{Answer Matching (\texttt{O.h})}
 & \texttt{O.h.1} & Specifies output schema and parsing tolerances explicitly and handles equivalent formats. \\
 & \texttt{O.h.2} & Prevents guessing across multiple-choice or narrow numerical ranges. \\
\cmidrule(lr){1-3}
Quality Measure (\texttt{O.i})
 & \texttt{O.i.1} & Ties continuous quality metrics to task reasoning and blocks degenerate metric gaming. \\
\bottomrule
\end{tabular}
\end{table*}

\section{Trajectory Error Taxonomy}
\label{app:error_taxonomy}

Across the $840$ solver trajectories per domain ($14$ models $\times 60$ tasks across the three builders), we analyze all $243$ failed Coding runs (excluding $22$ zero-step container or API startup failures where the agent never ran a command) and all $414$ Scientific Discovery runs below full marks ($175$ partial-credit and $239$ zero-score runs).

Following Grounded Theory~\citepapp{lu2026using}, we first sample $60$ runs per domain across builders and models and inspect their execution logs and grader outputs to write down the specific mistake in each run. We then group recurring mistakes into four main failure causes (bold rows in \cref{tab:error_taxonomy}, plotted in \cref{fig:trajectory_error_distribution}) and ten finer subcategories per domain (indented rows), and use DeepSeek-V4.1-Flash in DSH to label all $657$ trajectories under this taxonomy. To check labeling consistency, an independent second pass re-labels a blind random sample of $30$ trajectories per domain. We report Cohen's $\kappa$ at both levels of the taxonomy: \textbf{category $\kappa$} measures agreement across the four main failure causes ($\kappa = 0.89$ on Coding and $0.72$ on Scientific Discovery), and \textbf{subcategory $\kappa$} measures agreement across the ten subcategories ($\kappa = 0.82$ on Coding and $0.75$ on Scientific Discovery).

\begin{table}[!htb]
\centering
\caption{Grounded-theory error taxonomies for Coding ($n = 243$ failed runs) and Scientific Discovery ($n = 414$ runs below full marks) across the six $20$-task \method benchmarks.}
\label{tab:error_taxonomy}
\footnotesize
\setlength{\tabcolsep}{5.0pt}
\renewcommand{\arraystretch}{0.98}
\begin{tabularx}{\textwidth}{@{}l L r@{}}
\toprule
\textbf{Failure Cause} & \textbf{Observable Definition} & \textbf{Count (\%)} \\
\midrule
\multicolumn{3}{@{}l}{\textbf{Coding ($n = 243$ failed runs; $\kappa = 0.89$ category, $0.82$ subcategory)}} \\
\rowcolor{gray!10}\textbf{Missed Edge Cases} & \textbf{Passes the main test case but fails hidden boundary tests} & \textbf{101 (41.6)} \\
\quad Missing Edge-Case Branch & Implements the main change on the right file but omits a required boundary case & 101 (41.6) \\
\rowcolor{gray!10}\textbf{Broke Existing Tests or API} & \textbf{Breaks repository regression tests or violates required interfaces} & \textbf{40 (16.5)} \\
\quad Wrong Target Interface & Patches the wrong layer or implements a different function signature & 14 (5.8) \\
\quad Broad Refactor Regression & Rewrites shared code and breaks existing pass-to-pass regression tests & 12 (4.9) \\
\quad Exception or Output Mismatch & Implements the core logic but violates required exception or return formatting & 14 (5.8) \\
\rowcolor{gray!10}\textbf{Stopped on Weak Self-Tests} & \textbf{Stops after checking only existing or biased tests} & \textbf{30 (12.3)} \\
\quad Narrow Example-Test Anchoring & Scopes the patch only to the visible example tests in the repository & 23 (9.5) \\
\quad Self-Authored Test Bias & Writes or weakens custom tests so they pass a buggy patch & 6 (2.5) \\
\quad Misread Regression Evidence & Treats passing pre-existing tests as proof that the new feature works & 1 (0.4) \\
\rowcolor{gray!10}\textbf{Command Hang or Timeout} & \textbf{Shell loops or exhausted time/step budget before producing a patch} & \textbf{72 (29.6)} \\
\quad Unproductive File Exploration & Reads unrelated files across the repository without converging on an edit & 14 (5.8) \\
\quad Shell or Environment Breakdown & Hits hung shell commands, path errors, or command retry loops & 23 (9.5) \\
\quad Time or Step Budget Exhaustion & Reaches the $1{,}800\text{ s}$ or step limit before finalizing a valid patch & 35 (14.4) \\
\midrule
\multicolumn{3}{@{}l}{\textbf{Scientific Discovery ($n = 414$ runs below full marks; $\kappa = 0.72$ category, $0.75$ subcategory)}} \\
\rowcolor{gray!10}\textbf{Flawed Data Cleaning or Filtering} & \textbf{Errors in data filtering, missing-value handling, or subgroup setup} & \textbf{124 (30.0)} \\
\quad Omitted Grouping or Protocol Rules & Drops required control groups, covariates, or study constraints & 73 (17.6) \\
\quad Ad Hoc Sample Filtering & Filters rows, time windows, or denominators by convenience & 25 (6.0) \\
\quad Unaudited Missing-Value Codes & Fits models without filtering sentinel codes (such as $-99.99$) or missing rows & 26 (6.3) \\
\rowcolor{gray!10}\textbf{Wrong Statistical Model or Script} & \textbf{Misspecified statistical estimators or non-reproducible scripts} & \textbf{101 (24.4)} \\
\quad Confounded or Overfitted Model & Uses an unadjusted or overly flexible model that cancels the target effect & 29 (7.0) \\
\quad Non-Reproducible Scratch Script & Computes numbers in one-off shell commands outside the submitted script & 72 (17.4) \\
\rowcolor{gray!10}\textbf{Skipped Validation Check} & \textbf{Skips intermediate or end-to-end validation checks once code runs} & \textbf{29 (7.0)} \\
\quad Format-Only Self-Check & Checks only JSON schema formatting or repeat-run agreement & 9 (2.2) \\
\quad Skipped End-to-End Check & Skips end-to-end script execution or ignores runtime errors & 20 (4.8) \\
\rowcolor{gray!10}\textbf{Conclusion Contradicts Results} & \textbf{Submitted claims or intervals disagree with the agent's computed outputs} & \textbf{160 (38.6)} \\
\quad Estimate--Output Contradiction & Submits point estimates or intervals that disagree with script outputs & 83 (20.0) \\
\quad Missing Supporting Evidence & Omits required intermediate tables, diagnostics, or held-out predictions & 56 (13.5) \\
\quad Reversed or Overstated Verdict & Reports a conclusion opposite to or stronger than the computed $p$-value or effect & 21 (5.1) \\
\bottomrule
\end{tabularx}
\end{table}

\clearpage
\bibliographystyleapp{plain}
\bibliographyapp{refs}

\end{document}